\documentclass{article}
\usepackage{ijcai27}

\usepackage{times}
\usepackage{soul}
\usepackage{url}
\usepackage[hidelinks]{hyperref}
\usepackage[utf8]{inputenc}
\usepackage[small]{caption}
\usepackage{graphicx}
\usepackage{amsmath}
\usepackage{amsthm}
\usepackage{amssymb}
\usepackage{booktabs}
\usepackage{algorithm}
\usepackage{algorithmic}
\usepackage[switch]{lineno}
\usepackage{microtype}
\usepackage[utf8]{inputenc}
\usepackage[T1]{fontenc}
\usepackage{import}
\usepackage{multirow}
\usepackage{booktabs}
\usepackage{amssymb}
\usepackage{amsmath}
\usepackage{graphicx}
\usepackage[export]{adjustbox}
\usepackage{caption}
\usepackage{float}
\usepackage{subcaption}
\usepackage{tikz}
\usepackage[mode=buildnew]{standalone}
\usepackage{threeparttable}
\usepackage{ifthen}
\usepackage{lmodern}

\definecolor{Grey}{RGB}{229, 232, 232}
\definecolor{Blue}{RGB}{ 127, 179, 213 }

\usepackage{pifont}
\newcommand{\cmark}{\ding{51}}
\newcommand{\xmark}{\ding{55}}

\newcommand{\mb}[1]{\boldsymbol{#1}}

\newcommand{\modeln}{You Decode All-at-once Network}
\newcommand{\modelns}{YoDAN}

\title{\modelns{}: Non-autoregressive Handwritten Paragraph Recognition with Line-level Queries}

\author{
    Denis Coquenet
    \affiliations
    Univ Rennes, CNRS, IRISA - UMR 6074, F-35000 Rennes, France
    \emails
    denis.coquenet@irisa.fr
}

\newcommand{\ie}{\textit{i.e.}}
\newcommand{\eg}{\textit{e.g.}}

\newif\ifarxiv
\arxivtrue   

\ifarxiv\else
    \usepackage{xr-hyper}
\fi

\begin{document}

\maketitle

\begin{abstract}
The handwritten text recognition task is traditionally handled by a line-level two-stage pipeline, combining a segmentation stage and a recognition stage. A recent trend has focused on end-to-end page-level recognition by relying on autoregressive decoding strategies. While the former approach involves limited context and language modeling, the latter is prone to long inference times. This paper focuses on paragraph text recognition as a compromise.
We propose \modelns{} (\modeln{}) that recognizes the whole text from a paragraph image through a non-autoregressive prediction stage, reaching a favorable trade-off between recognition performance and prediction time than the state-of-the-art approaches.
The model associates a set of queries to each text line. The queries of all lines are processed all together in a single transformer decoding stage to drastically reduce the inference time while benefiting from the whole context.
The proposed method reaches an average character error rate of 2.43\% across 6 datasets, the best among CTC-based approaches. It trails the most accurate autoregressive approach (DAN, 1.88\%) by 0.55 CER points, while being 172 times faster.
Source code and trained models will be released upon acceptance.
 
\end{abstract}

\section{Introduction}

The Handwritten Text Recognition (HTR) task refers to the automatic extraction of text from digitized images of documents. This task encompasses important challenges: 1) the visual aspect of text may vary a lot depending on the language, the writing tool, the digitization process, the period of time, or the writer, 2) modeling the language to recognize is crucial to correct visual ambiguities that can appear in the document (stains, distorted writings), 3) the layout can be very heterogeneous from one document to another, so the natural reading order can be difficult to retrieve from one paragraph to another (\eg, multi-column documents, newspapers, free-form paper).

\begin{figure}[t!]
    \includegraphics[width=\linewidth]{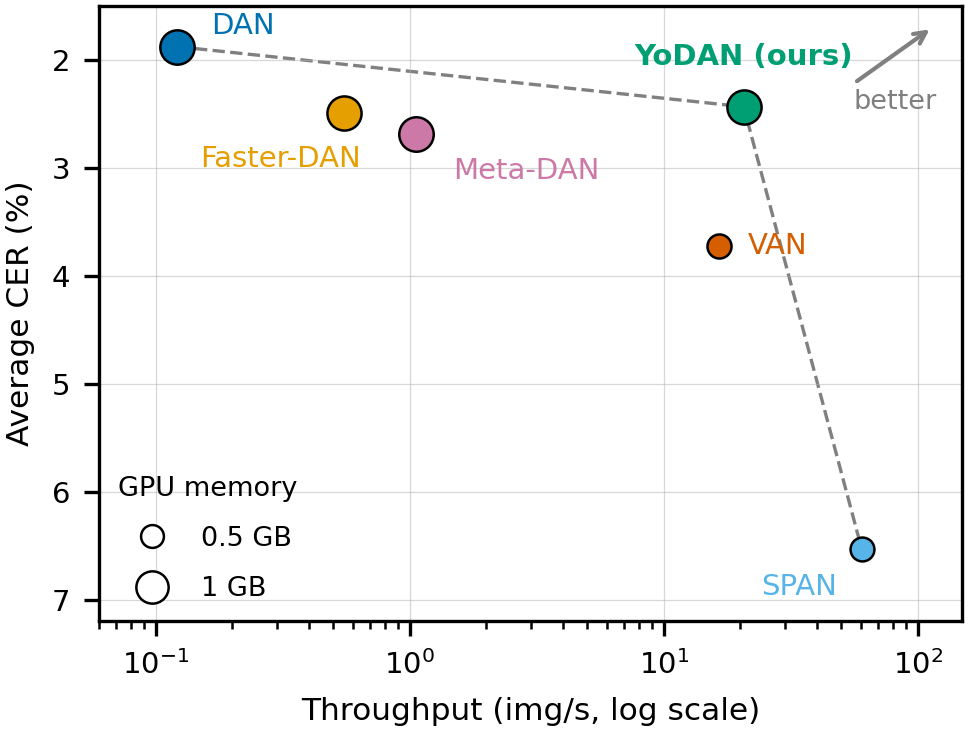}
    \caption{Comparison of \modelns{} with state-of-the-art approaches in terms of character error rate (CER) and throughput (top right is better). Results are averaged over the test sets of IAM, BRESSAY, Esposalles, CASIA-2, RIMES-2011 and READ-2016 datasets. Marker area is proportional to GPU memory requirements. \modelns{} provides an interesting trade-off between recognition accuracy and inference speed.}
    \label{fig:tradeoff-diagram}
\end{figure}

Traditionally, this task relies on a two-step approach which includes a prior text detection stage before the recognition takes place. The segmentation part is generally handled by a pixel-level segmentation technique \cite{Renton2018,Boillet2020} or an object detection approach \cite{Chung2019,Carbonell2020} based on bounding box predictions. The granularity of the pipeline has evolved through the decades from isolated characters \cite{Arica2001,Blumenstein2003} to words \cite{ElYacoubi1999,Graves2008}, lines \cite{Wigington2017,Michael2019,Coquenet2020}, then paragraph images. 
As in the literature, a paragraph here denotes a single column of text.
More recently, the Document Attention Network (DAN) \cite{DAN} and its extensions \cite{FasterDAN,MetaDAN} focused on end-to-end page-level recognition, in which the model implicitly learns the reading order through text supervision only.

This granularity directly impacts the design of dedicated models and training strategies. 
On the one hand, word- and line-level approaches require many segmentation annotations and the available context is limited during recognition, reducing the language modeling ability of the model. Moreover, they involve noisy segmentations due to the overlap between adjacent text lines. However, the reading order is very easy (\eg, left-to-right for Latin languages), the images to process are rather small, and the Connectionist Temporal Classification \cite{Graves2006} can be used as a single-pass recognition decoding process. 
On the other hand, page-level approaches benefit from the whole page context for language modeling and do not require any segmentation annotation. However, they imply processing large input images, requiring more powerful hardware, and an iterative decoding process leading to longer inference times.

In this work, we propose \modelns{} (\modeln{}), which includes a novel single-pass paragraph-level HTR decoding strategy. As shown in Figure \ref{fig:tradeoff-diagram}, it offers a good trade-off between recognition accuracy and inference speed. This strategy is based on the definition of a set of  line-level queries that are processed all together through a transformer decoder module to interact with one another and benefit from the whole paragraph context.

The major contributions of this work are as follows:

\begin{itemize}
    \item We propose a non-autoregressive decoding strategy for handwritten paragraph recognition, combining line-level queries, multi-token prediction and line-level CTC supervision in a single decoding pass.
    \item We provide an extensive evaluation across 6 datasets, comparing \modelns{} with 5 competitive approaches sharing the same encoder in terms of recognition performance and hardware requirements.
    \item \modelns{} reaches an average CER of 2.43\%, the lowest among the evaluated CTC-based approaches. It offers a favorable trade-off between recognition performance and prediction time, trailing the most accurate autoregressive approach (DAN) by 0.55 CER points while being 172 times faster on average.
\end{itemize}

\section{Related Work}

Handwritten Text Recognition (HTR) approaches can be divided into three main categories: alignment-based, autoregressive and hybrid approaches.

The \textit{alignment-based approaches} were first proposed to provide a way to predict a whole sequence of characters without explicit segmentation for word and line images, reducing the need for annotations. In 2006, the Connectionist Temporal Classification \cite{Graves2006} loss was proposed to handle the one-dimensional sequence alignment problem between a sequence of image feature frames and the ground-truth text sequence, enabling line-level HTR applications \cite{Yousef2020,Coquenet2020}. The main constraint of this approach is that it requires a one-dimensional probability lattice for the whole image. However, the CTC loss was successfully applied to whole paragraph images by relying on reshaping operations. The Simple Predict and Align Network (SPAN) \cite{SPAN} leverages row concatenation, while OrigamiNet \cite{OrigamiNet} relies on bilinear interpolation to simulate a single large text line representing the whole paragraph. The main advantage of alignment-based approaches is their single-pass decoding process leading to fast inference. While these works provide fast single-pass approaches, their reliance on purely convolutional networks prevents them from benefiting from the global context, favoring instead neighborhood dependencies, which could explain their less competitive recognition accuracy. \modelns{} also belongs to this family, as it relies on CTC during its single decoding pass. However, it leverages a transformer decoder so that all queries can benefit from one another, and alignment is performed at line level.

The \textit{autoregressive approaches} rely on an iterative prediction process in which the text tokens are predicted sequentially. A text token generally represents a character \cite{DAN} or a subword obtained by the Byte-Pair Encoding algorithm \cite{DANIEL}. This formulation explicitly models the language by considering the probability of the next token given the previous ones. Autoregressive approaches leverage attention mechanisms to generate successive latent representations of tokens, supervised with the cross-entropy loss. Contrary to alignment-based approaches, these approaches can be applied to any granularity. Some works focus on text line recognition \cite{TROCR,Barrere2024}, while early attempts at the paragraph level date back to 2017 \cite{Bluche2017}, before the Transformer era \cite{Vaswani2017}. More recently, the Document Attention Network (DAN) \cite{DAN} was successfully applied to page and double-page images. However, the training of the attention mechanism becomes more complex as the image size grows, requiring curriculum learning and synthetic documents to reduce training time \cite{DAN}. Moreover, the inference time scales linearly with the length of the target text sequence. The Faster-DAN \cite{FasterDAN} and the Meta-DAN \cite{MetaDAN} have been proposed to reduce the number of decoding iterations, by parallelizing the decoding of each text line, or by predicting several successive tokens per decoding iteration, respectively. 
Large vision-language models have recently been applied to HTR \cite{Churro2025,Boillet2026}, but they remain inconsistent on historical and non-English documents.

The \textit{hybrid approaches} make use of both alignment-based and iterative strategies. The model successively predicts the text lines until reaching the end of the textual content. To our knowledge, only two works leverage this technique for paragraph recognition. In \cite{Bluche2016}, an MDLSTM architecture is used to iteratively generate the latent representations of the text lines, with CTC supervision. The Vertical Attention Network (VAN) \cite{VAN} follows a similar paradigm, but relies on an FCN encoder and the attention mechanism is limited to the vertical axis to reduce the complexity. 

\begin{figure*}[ht!]
    \centering
        \includegraphics[width=\textwidth]{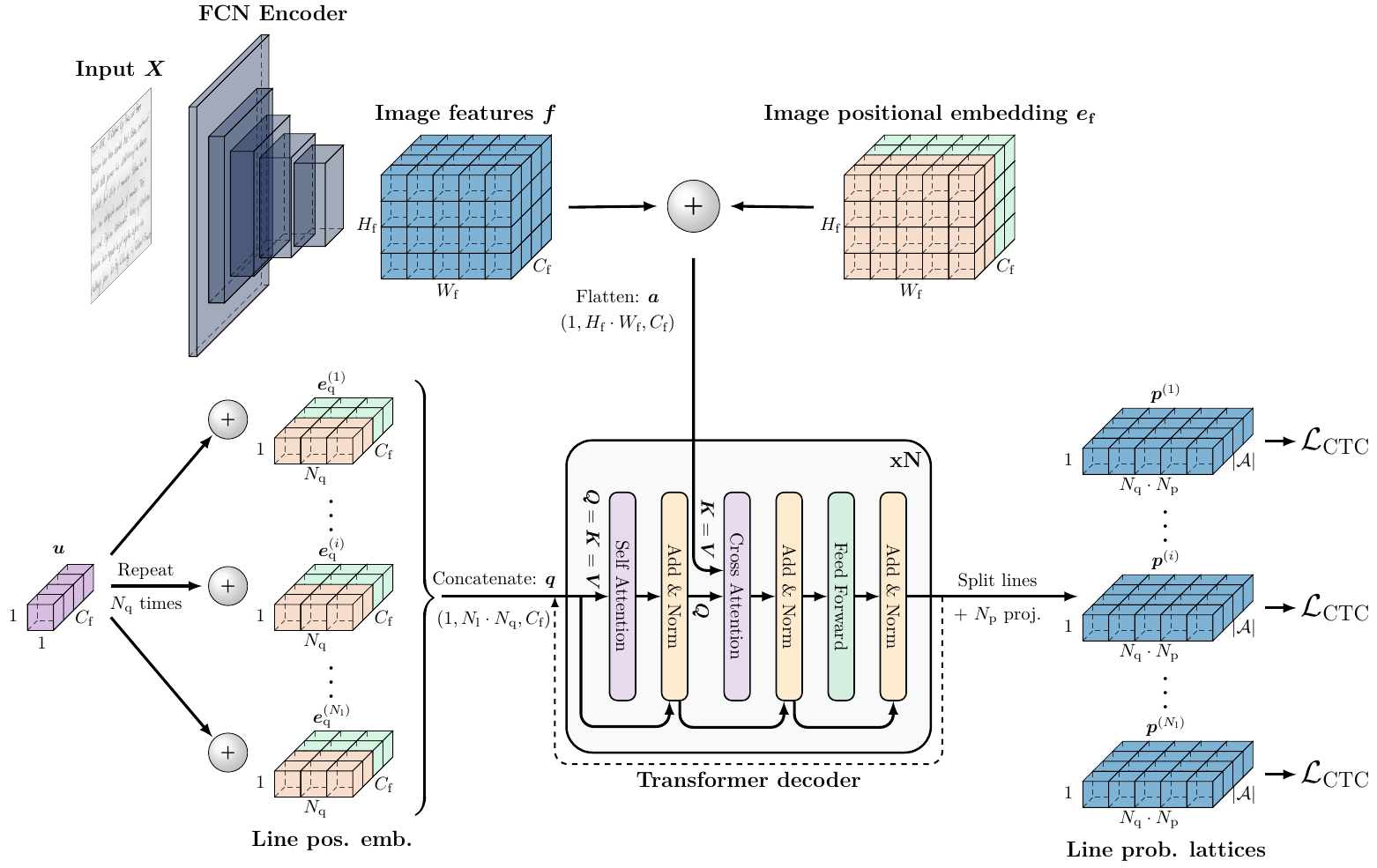}
    \caption{\modelns{} framework. Image features $\mb{f}$ are extracted by a Fully Convolutional Network. A single learned vector $\mb{u}$, combined with positional encodings of the line and token indices, forms $N_\text{l} \cdot N_\text{q}$ query tokens, grouped into $N_\text{l}$ line queries of $N_\text{q}$ tokens each. Each line query is responsible for the prediction of one text line. All line queries are processed together through a single transformer decoding stage, so that they can benefit from one another and model global textual context. Training uses a CTC loss applied to each line.}
    \label{fig:architecture}
\end{figure*}

\modelns{} builds on two ideas of the DAN family: line-aware queries, introduced in Faster-DAN~\cite{FasterDAN} through document positional encoding, and multi-token prediction, introduced in Meta-DAN~\cite{MetaDAN} to reduce the number of decoding steps. Both remain autoregressive, as the tokens of each line are still generated iteratively with a cross-entropy loss. Our contribution is to remove autoregression: all queries are decoded in a single pass and supervised with a line-level CTC loss, which relaxes the strict alignment between queries and characters. This follows the use of queries in DETR \cite{DeTR} and Perceiver \cite{Perceiver}, and the idea of non-autoregressive decoding studied for scene text spotting \cite{Zhang2022}. However, to our knowledge, it has not been applied to multi-line handwriting recognition.

\section{\modelns{} framework}

We propose the \modelns{} (\modeln{}) framework as an end-to-end approach for paragraph-level text recognition, illustrated in Figure \ref{fig:architecture}. It relies on an encoder-decoder architecture. The encoder is in charge of extracting relevant visual features from the input image. The transformer-based decoder processes a fixed set of line queries to extract a fixed-size latent representation for all text lines in the image. The final transcription is obtained by concatenating the CTC decoding result of each line prediction.

\paragraph{Problem formulation.}
Let $\mb{X} \in \mathbb{R}^{H \times W \times 3}$ be an RGB-encoded input paragraph image of height $H$ and width $W$. 
The goal is to predict $\mb{y} = [\mb{y}^{(1)}, \ldots{}, \mb{y}^{(L)}]$, the sequence of $L$ text lines composing the document.
Each text line can be represented as $\mb{y}^{(i)} = [y^{(i)}_1, \ldots{}, y^{(i)}_{l_i}]$ of length $l_i$, with $y^{(i)}_k \in \mathcal{A}^\text{char}$, and where $\mathcal{A}^\text{char}$ is a given alphabet. 
This alphabet is extended with the CTC blank token as $\mathcal{A} = \mathcal{A}^\text{char} \cup \{ \text{<blank>} \}$.

\paragraph{Image processing.}  Image features $\mb{f} \in \mathbb{R}^{H_\text{f} \times W_\text{f} \times C_\text{f}}$ are computed from the input image through a Fully Convolutional Network (FCN), reducing the height and width of the latent representation.
We opted for an FCN as an image feature extractor as it is able to deal with input images of variable sizes without distortion, and it can reach state-of-the-art performance for this task \cite{MetaDAN} while being computationally efficient compared to transformer-based encoders. For the needs of the transformer decoder, position-aware features $\mb{a}$ are then computed through element-wise addition with a 2D positional embedding $\mb{e}_\text{f}$ and a flatten operation, following the literature \cite{DAN,MetaDAN,DANIEL}. 
In summary:
\begin{equation}
    \mb{a} = \text{flatten}(\text{encoder}(\mb{X}) +\mb{e}_\text{f}).
\end{equation}

\paragraph{Line-level query-based decoding strategy.}
To be able to recognize all characters at once, without prior knowledge of the input image, we must estimate maximum values for the target dataset. We define $N_\text{l}$ as the maximum number of lines to recognize in the paragraph, and $N_\text{c}$ as the maximum number of characters per line. 
Accordingly, the decoder involves $N_\text{l}$ line queries $\mb{q}^{(i)}$, each containing $N_\text{q}$ token queries $\mb{q}^{(i)}_j \in \mathbb{R}^{C_\text{f}}$. 

Instead of training one query vector per line and per position, we use a single trainable vector $\mb{u} \in \mathbb{R}^{C_\text{f}}$, shared by all queries, combined with fixed sinusoidal positional encodings.
This limits the number of extra parameters while achieving on-par or better recognition performance (see Section \ref{sec:query-strategy}). 
Inspired by Faster-DAN \cite{FasterDAN}, the positional encoding encodes the line index in half of the channels and the token index in that line in the other half.
Thus, the decoder input $\mb{q} = [\mb{q}^{(1)}, \ldots{}, \mb{q}^{(N_\text{l})}] \in \mathbb{R}^{N_\text{l} \cdot N_\text{q} \times C_\text{f}}$ is computed as follows:
\begin{equation}
    \label{eq:query}
    \mb{q}^{(i)} = \mb{u} + \mb{e}_\text{q}^{(i)},
\end{equation}
where $\mb{u}$ is broadcast over the $N_\text{q}$ tokens, and where $\mb{e}_\text{q}^{(i)} \in \mathbb{R}^{N_\text{q} \times C_\text{f}}$ is the positional embedding matrix, encoding the $i$-th line index for half channels, and the token index $j \in [1, N_\text{q}]$ in the other half.

\paragraph{Decoding.}
The position-aware line queries $\mb{q}$ are processed through $N$ transformer decoder layers with the position-aware image features $\mb{a}$ as keys and values. It results in the output $\mb{o} \in \mathbb{R}^{N_\text{l} \cdot N_\text{q} \times C_\text{f}}$. $\mb{o}$ is split back into line-level outputs $\mb{o}^{(i)} \in \mathbb{R}^{N_\text{q} \times C_\text{f}}$ such that $\mb{o} =[\mb{o}^{(1)}, \ldots{}, \mb{o}^{(N_\text{l})}]$. 
As in Meta-DAN \cite{MetaDAN}, we rely on a multi-token prediction strategy for efficient computation, reducing the number of queries and thus the impact of the quadratic complexity of the self-attention layers. The output of the decoder associated with each query is projected by $N_\text{p}$ separate linear projection layers of weights $\mb{W}^k \in \mathbb{R}^{C_\text{f} \times |\mathcal{A}|}$, with $k \in [1, \ldots{}, N_\text{p}]$. Thus, $N_\text{p}$ score prediction vectors $\mb{s}^{(i)}_{a} \in \mathbb{R}^{|\mathcal{A}|}$ are computed per query token $\mb{q}^{(i)}_j$ as follows:
\begin{equation}
    \mb{s}^{(i)}_{a} = \mb{o}^{(i)}_{j}\mb{W}^k,
\end{equation}
with $a=N_\text{p}(j-1)+k$, and $\mb{s}^{(i)} \in \mathbb{R}^{N_\text{q}\cdot{}N_\text{p} \times |\mathcal{A}|}$.

Those score prediction vectors assign a score to each token of the alphabet $\mathcal{A}$. Finally, line-level probability lattices $\mb{p}^{(i)}$ are computed through softmax activation:
\begin{equation}
     \mb{p}^{(i)}_{a} = \operatorname{softmax}(\mb{s}^{(i)}_{a}).
\end{equation}

\paragraph{Loss.}
The \modelns{} architecture is trained through text supervision only, by aggregating line-level CTC losses, \ie{}, the probability lattice $\mb{p}^{(i)}$ associated with each text line $i$ is aligned with the ground truth of the corresponding line $\mb{y}^{(i)}$. 
To mark the end of the paragraph, we append a single null target line, $\mb{y}^{(L+1)} = \varnothing$, with a reduced loss weight $\lambda_{L+1}$. Supervising every remaining line query to output only blanks would overwhelm the loss with blank targets, so only this one line is supervised. At inference, any prediction that follows a blank line prediction is discarded.

The paragraph-level loss is a weighted sum of all the line-level CTC losses:
\begin{equation}
    \mathcal{L}(\mb{p}, \mb{y}) = \sum_{i=1}^{L+1} \lambda_i \mathcal{L}_\text{CTC}(\mb{p}^{(i)}, \mb{y}^{(i)}).
\end{equation}

In order to stabilize training, we introduce an auxiliary loss by applying the same prediction and supervision strategy to an intermediate latent representation $\mb{o}_\text{aux}$, obtained after $N/2$ transformer layers, and leading to the probability lattice $\mb{p}_\text{aux}$:
\begin{equation}
    \mathcal{L}_\text{global} = \mathcal{L}(\mb{p}, \mb{y}) + \lambda_\text{aux} \mathcal{L}(\mb{p}_\text{aux}, \mb{y}).
\end{equation}

\section{Experimental study}

\subsection{Datasets}
We evaluated the proposed approach on 6 paragraph-level public datasets, covering 6 languages: BRESSAY \cite{BRESSAY}, CASIA-2 \cite{CASIA}, Esposalles \cite{ESPOSALLES}, IAM \cite{IAM}, READ-2016 \cite{READ2016}, RIMES-2011 \cite{RIMES2011}. Detailed features of each dataset can be found in the supplementary material (Appendix \ref{S-appendix:datasets}).

\subsection{Training strategy}
We follow the training strategy of Meta-DAN \cite{MetaDAN} (all details can be found in that paper), which includes the following main items:
\begin{itemize}
    \item Input images are preprocessed to reach 150 DPI, preserving their original aspect ratio. Data augmentation is applied with a probability of 90\%.
    \item The encoder is pretrained on the target dataset with line-level images and 25\% of synthetic images generated from target training annotations. A temporary decoder including a single linear decision layer is used at this step, combined with CTC loss supervision.
    \item The main training relies on a curriculum strategy which involves synthetic paragraph generation. The first generated images contain a single text line, then several, until representing full paragraphs. As training progresses, the proportion of synthetic paragraphs used for training then decreases from 100\% to 10\%.
\end{itemize}

More precisely, the current maximum number of text lines $L_\text{curr}$ for the generated synthetic images during the curriculum stage is given by the following power-law scheduler formulation:
\begin{equation}
    \label{eq:scheduler}
   L_\text{curr} = L_\text{min} + (L_\text{max}-L_\text{min}) \cdot{} r^\gamma, 
\end{equation}
with $L_\text{min}$ and $L_\text{max}$ the minimum and maximum numbers of text lines per paragraph, $r \in [0,1]$ the current progression ratio within the curriculum stage, and $\gamma$ a hyperparameter.

In addition, we apply a similar strategy to the line queries $\mb{q}^{(i)}$, \ie{}, we set the number of line queries to use to match the maximum number of text lines in the synthetic paragraphs during the curriculum process.

\begin{table*}[ht!]
    \centering
    \caption{Performance comparison in terms of CER (\%) with state-of-the-art approaches on six paragraph-level datasets. All models share the same FCN-256 encoder. Line-level pretraining results (oracle segmentation) are given as reference. Best and second-best CER are shown in bold and underlined, respectively. $\dagger$/$\ddagger$: \modelns{} is significantly better/worse than this method (paired permutation test, Holm-corrected per dataset, $\alpha=0.05$).}
    \label{tab:sota-cer}
    \begin{tabular}{l c c c c c c c }
        \toprule
        Approach & BRESSAY & CASIA-2 & Esposalles & IAM & READ-2016 & RIMES-2011 & Avg \\
        \midrule 
        \textit{Line-level pretraining}\\
        FCN-256 + CTC decoder & 3.68 & 2.41 & 1.07 & 5.03 & 4.78 & 2.92 & 3.32\\
        \midrule
        \textit{Paragraph-level training} \\
        SPAN & 5.03$^{\dagger}$ & 10.21$^{\dagger}$ & 1.10$^{\dagger}$ & 6.82$^{\dagger}$ & 9.10$^{\dagger}$ & 6.95$^{\dagger}$ & 6.54 \\
        VAN & 5.26$^{\dagger}$ & 1.92$^{\dagger}$ & 5.21$^{\dagger}$ & 3.98 & 4.45 & 1.53 & 3.73 \\
        DAN & \textbf{2.39}$^{\ddagger}$ & \textbf{0.65}$^{\ddagger}$ & \textbf{0.35} & \textbf{3.65}$^{\ddagger}$ & \textbf{2.88}$^{\ddagger}$ & \textbf{1.34}$^{\ddagger}$ & \textbf{1.88} \\
        Faster-DAN & \underline{2.55}$^{\ddagger}$ & \underline{1.38} & 1.99$^{\dagger}$ & \underline{3.76} & 3.75 & \underline{1.50} & 2.49 \\
        Meta-DAN & 3.22 & 1.99$^{\dagger}$ & 0.52$^{\dagger}$ & 4.60$^{\dagger}$ & 4.18 & 1.58 & 2.68 \\
        \modelns{} (ours) & 3.24 & 1.48 & \underline{0.38} & 3.98 & \underline{3.70} & 1.82 & \underline{2.43} \\
        \bottomrule
    \end{tabular}
\end{table*}

\subsection{Default configuration and hyperparameters}
If not stated otherwise, we use the following configuration. We use the state-of-the-art Meta-DAN encoder \cite{MetaDAN}, referred to as FCN-256, for feature extraction, leading to $H_\text{f}=\frac{H}{32}$, $W_\text{f}=\frac{W}{8}$ and $C_\text{f}=256$. The decoder is made up of $N=8$ transformer layers with a hidden dimension of 256, 4 attention heads, and a feedforward dimension of 256. The pretraining stage is performed over 5 million images with a mini-batch size of 16, the Adam optimizer and a learning rate of $10^{-4}$. The main training is performed over 2.5 million images with a mini-batch size of 4, the Adam optimizer and a learning rate of $10^{-4}$ for the decoder and $10^{-5}$ for the pretrained encoder. The following strategy is used: 500k synthetic single-line images, to train the decoder on easy samples, followed by the curriculum phase over 1M synthetic images relying on a linear scheduler ($\gamma=1$, other values are compared in Appendix~\ref{S-sec:scheduler}) from $L_\text{min}=1$ to at most $L_\text{max}=25$ lines per generated paragraph; real images are then introduced by linearly decreasing the synthetic ratio from 100\% to 10\% over 500k images; finally, 500k additional images are used to complete the training with 90\% real target images. Both pretraining and training are performed with PyTorch and automatic mixed precision, using a single H100 GPU. 

We use the following \modelns{}-specific hyperparameters: $\lambda_\text{aux}=0.25$ for the auxiliary loss component, $\lambda_i=1\, \forall i \in [1, L]$ for text lines and $\lambda_{L+1}=0.1$ for the final blank line.
To satisfy the properties of the evaluated datasets, we set the maximum number of lines to $N_\text{l}=25$, the maximum number of queries per line to $N_\text{q}=100$ and the number of predictions per query to $N_\text{p}=2$. 
We keep all these hyperparameters exactly the same from one dataset to another to show the robustness of the proposed approach.

\subsection{Evaluation}
Performance is evaluated in terms of Character Error Rate (CER), computed as the normalized Levenshtein distance between the predicted text sequence and the ground truth. To provide a robust comparison of models, we also estimate the number of processed images per second (throughput), the number of floating-point operations (FLOPs), the GPU memory usage and the number of parameters: these metrics are computed as an average over the test set for predictions performed one image at a time, relying on a single H100 GPU. We do not use any external data, explicit language model, or lexicon constraints.

\subsection{Results}

\subsubsection{Comparison with state-of-the-art approaches.}

We compare \modelns{} with CTC-based approaches, namely alignment-based (SPAN) and hybrid (VAN), and with autoregressive approaches (DAN, Faster-DAN, Meta-DAN). They were selected for their state-of-the-art results, dataset-independent hyperparameters (discarding OrigamiNet) and absence of external pretraining (discarding DANIEL). For fairness, all models are retrained with the same procedure and the same pretrained FCN-256 encoder, designed for Meta-DAN and not tuned for \modelns{}. Note however that Meta-DAN and Faster-DAN relied on transfer learning from the DAN training as they involved less stable training.

Table~\ref{tab:sota-cer} gives the CER, with significance markers from paired permutation tests, where paragraphs from the same page are aggregated into a single sample (Holm-corrected per dataset, more details in Appendix~\ref{S-appendix:stats}). Each model was trained once, so the tests capture test-set variability but not training variability, and the smallest datasets (Esposalles, READ-2016) have limited power. Figure~\ref{fig:tradeoff-diagram} shows the CER/throughput trade-off. Complementary metrics, namely WER, FLOP, memory and model sizes are given in Appendix~\ref{S-appendix:sota-full}.

The single-pass SPAN is by far the fastest (60.28 images/s) but its average CER is far behind the other approaches, with 6.54\%. 
DAN is the most accurate (1.88\%), leading on all datasets and significantly better than \modelns{} on five of them, but it is the slowest, needing several seconds per image. 
Faster-DAN and Meta-DAN remain slow (0.55 and 1.06 images/s), which can be prohibitive for many real-world use cases. 
VAN, with line-level attention, reaches 3.73\% at 16.49 images/s. 
\modelns{} reaches the second-best average CER (2.43\%) at 20.65 images/s, \ie{} 172 times faster than DAN. 
Overall, \modelns{} is significantly better than SPAN on all datasets and than VAN and Meta-DAN on three each, with no significant difference elsewhere. Also, it is one to two orders of magnitude faster than the autoregressive models.

Since \modelns{} decodes a fixed set of line queries and discards every prediction after the first blank line, a line wrongly predicted as blank would truncate the rest of the paragraph. To assess this potential limitation, we compare the predicted and ground-truth numbers of lines for all models (Table~\ref{tab:line-count}). The errors follow the decoding strategy of each model. SPAN is the least reliable (86.15\% of exact counts), as lines can be mixed up, split or merged when decoded from concatenated features. Autoregressive models can stop too early when the end-of-sequence token is predicted prematurely (1.07\% of fewer lines for DAN, 3.15\% for Meta-DAN), while VAN tends to continue for too long (3.68\% of extra lines). Faster-DAN may miss or duplicate whole lines after its first pass, but rarely does (0.58\% and 0.83\%). \modelns{} reaches an exact-count rate of 98.64\%, comparable to those of DAN (98.61\%) and Faster-DAN (98.58\%), with few missing (0.63\%) or additional lines (0.73\%): the feared truncation is thus rare, and less frequent than premature stopping in DAN. Note that an exact count does not guarantee a correct line alignment. Detailed results per dataset are given in Appendix~\ref{S-appendix:line-counting}.

\begin{table}[t]
    \centering
    \small
    \caption{Percentage of test images whose predicted number of lines is lower than, equal to, or higher than the ground truth, averaged over the six datasets. Rows may not sum to 100\% due to rounding.}
    \label{tab:line-count}
    \begin{tabular}{lccc}
        \toprule
        & Fewer (\%)$\downarrow$ & Exact (\%)$\uparrow$ & More (\%)$\downarrow$ \\
        \midrule
        SPAN         & 4.70 & 86.15 & 9.15 \\
        VAN          & \textbf{0.56} & 95.75 & 3.68 \\
        DAN          & 1.07 & \underline{98.61} & \textbf{0.32} \\
        Faster-DAN   & \underline{0.58} & 98.58 & 0.83 \\
        Meta-DAN     & 3.15 & 93.21 & 3.63 \\
        \modelns{}   & 0.63 & \textbf{98.64} & \underline{0.73} \\
        \bottomrule
    \end{tabular}
\end{table}

In the following experiments and ablation studies, we focus on two datasets: IAM, the reference dataset for HTR, and CASIA-2 to highlight the extreme case of a large character set (2,677 characters).

The ablations of Tables \ref{tab:ablation-query}-\ref{tab:ablation} were run with a larger encoder (FCN-TR-512, Appendix \ref{S-appendix:encoder}), which we used during development. FCN-TR-512 does not improve the average CER over FCN-256 (2.48\% vs. 2.43\%, Appendix C), so the ablations should be read as indications of trends rather than as a validation of the exact configuration of Table \ref{tab:sota-cer}.

\subsubsection{Impact of the querying strategy.}
\label{sec:query-strategy}
We compare four strategies for the learned part $\mb{u}^{(i)}_j \in \mathbb{R}^{C_\text{f}}$ (Equation \ref{eq:query}) of the query tokens $\mb{q}^{(i)}_j = \mb{u}^{(i)}_j + \mb{e}_{\text{q},j}^{(i)}$: (1) none, $\mb{u}^{(i)}_j = \mb{0}$, so that only the positional embedding is used; (2) a single vector shared by all lines and positions, $\mb{u}^{(i)}_j = \mb{u}$ (our default); (3) one vector per token position, shared across lines, $\mb{u}^{(i)}_j = \mb{u}_j$; (4) one distinct vector per line and position.

\begin{table}[ht!]
    \centering
    \caption{Comparison of querying strategies on IAM and CASIA-2 test sets with the FCN-TR-512 encoder ($N_\text{q}=100, N_\text{p}=2$).}
    \label{tab:ablation-query}
    \begin{tabular}{l c c c }
        \toprule
        Query & \# different & \multicolumn{2}{c}{CER (\%)}\\
         strategy & queries&  IAM & CASIA-2\\
        \midrule 
        No learnable query & 0 & 4.10 & 1.23\\
        Same for all & 1& \textbf{3.99} & \textbf{1.19}\\
        Shared across lines & $N_\text{q}$ & 4.09 & 1.39\\
        Different for all &$N_\text{q}\cdot{}N_\text{l}$ & 4.01 & 1.33\\
        \bottomrule
    \end{tabular}
\end{table}

As can be seen from Table \ref{tab:ablation-query}, while the results are rather stable, strategy (2) works best with a CER of 3.99\% for IAM and 1.19\% for CASIA-2. In addition, it involves a very limited number of extra trainable weights for the queries: a single vector of $C_\text{f}=512$ values.

\subsubsection{Impact of the hyperparameters.}

Table \ref{tab:ablation-hyperparameters} studies the loss, the number of queries per line $N_\text{q}$ and the number of predictions per query $N_\text{p}$. With the Cross-Entropy (CE) loss, prediction $p^{(i)}_a$ is strictly associated with the $a$-th character of the $i$-th line, which requires $N_\text{q}\cdot N_\text{p} \geq l_i$, whereas the CTC loss optimizes the alignment over all $N_\text{q}\cdot N_\text{p}$ predictions of a line. For the same couple $(N_\text{q}, N_\text{p})$, CTC outperforms CE by a large margin (\eg, 4.11\% vs. 5.47\% on IAM for $N_\text{q}{=}50$, $N_\text{p}{=}2$). We hypothesize this is because CTC relaxes the strict alignment constraint, which balances the supervision across queries. With CTC, the accuracy is mostly affected by $N_\text{p}$: $N_\text{p}{=}4$ degrades results (3.76\% on CASIA-2), as each query must predict more characters, while $N_\text{p}\in\{1,2\}$ perform comparably. Our default configuration ($N_\text{q}{=}100$, $N_\text{p}{=}2$) is a trade-off for both datasets. Training was unstable for $N_\text{q}{=}200$ on IAM. This is likely due to the higher complexity of training the attention process for a greater number of queries.

\begin{table}[ht!]
    \centering
    \caption{Impact of the loss and decoder hyperparameters on IAM and CASIA-2 test sets with the FCN-TR-512 encoder.}
    \label{tab:ablation-hyperparameters}
    \begin{tabular}{c c c c c }
        \toprule
         Supervision & \multirow{2}{*}{$N_\text{q}$}  &\multirow{2}{*}{$N_\text{p}$}  & \multicolumn{2}{c}{CER (\%)}\\
         loss &  & &  IAM & CASIA-2 \\
        \midrule 
        CE & 25 & 4 & 6.93 & 3.32 \\
        CE & 50 & 2 & 5.47 & 2.61 \\
        CE & 100 & 1 & 5.11 & 1.96 \\
        \midrule 
        CTC & 50 & 2 & 4.11 & 1.08 \\
        CTC & 50 & 4 & 4.36 & 3.76 \\
        CTC & 100 & 1 & 4.35 & \textbf{1.02 }\\
        CTC & 100 & 2 & \textbf{3.99} & 1.19 \\
        CTC & 200 & 1 & 100.00 & 1.08 \\
        \bottomrule
    \end{tabular}
\end{table}

\subsubsection{Ablation study.}

We ablate the main components of the training strategy in Table~\ref{tab:ablation}. 

\begin{table}[ht!]
    \centering
    \caption{Ablation study. The CER(\%) is given for the IAM and CASIA-2 test sets with the FCN-TR-512 encoder ($N_\text{q}=100, N_\text{p}=2$). }
    \label{tab:ablation}
    \begin{tabular}{l c c}
        \toprule
          & IAM & CASIA-2\\
        \midrule 
        Full model & \textbf{3.99} & \textbf{1.19}\\
        \midrule
        (1) - line-level supervision & 4.60 & 1.23\\
        (2) - interaction between lines & 4.06 & 1.40\\
        (3) - curriculum queries & 79.25 & 100.00\\
        (4) - auxiliary loss  & 100.00 & 100.00\\
        \bottomrule
    \end{tabular}
\end{table}

Applying the CTC loss directly to the whole paragraph (1), without line-level alignment, degrades the CER from 3.99\% to 4.60\% on IAM, and slightly increases on CASIA-2 by 0.04 point. It shows that line-specific queries can be beneficial for the recognition.

To assess whether the line queries benefit from one another, we also forbid any interaction between lines in the self-attention layers, using a block-diagonal mask (2). The $N_\text{q}$ queries of a line only attend to each other, while cross-attention to the image features is unchanged. It leads to a CER increase of +0.21 point on CASIA-2 and +0.07 point on IAM. We hypothesize that the interactions between line queries can help coordinate them, to avoid focusing on the same line. We assume that this effect would be more impactful for page-level recognition with complex layouts.

Also, we note that two components are essential for optimization: the alignment of the number of line queries with the maximum number of text lines of the synthetic paragraphs generated during the curriculum stage (3), and the auxiliary loss (4). Discarding either of them prevents the model from converging, with a CER between 79.25\% and 100.00\% on both datasets.

\subsubsection{Visualization of the decoding process.}

\begin{figure}[ht]
    \centering
    \begin{subfigure}[c]{0.45\textwidth}
        \centering
        \includegraphics[width=\textwidth, frame]{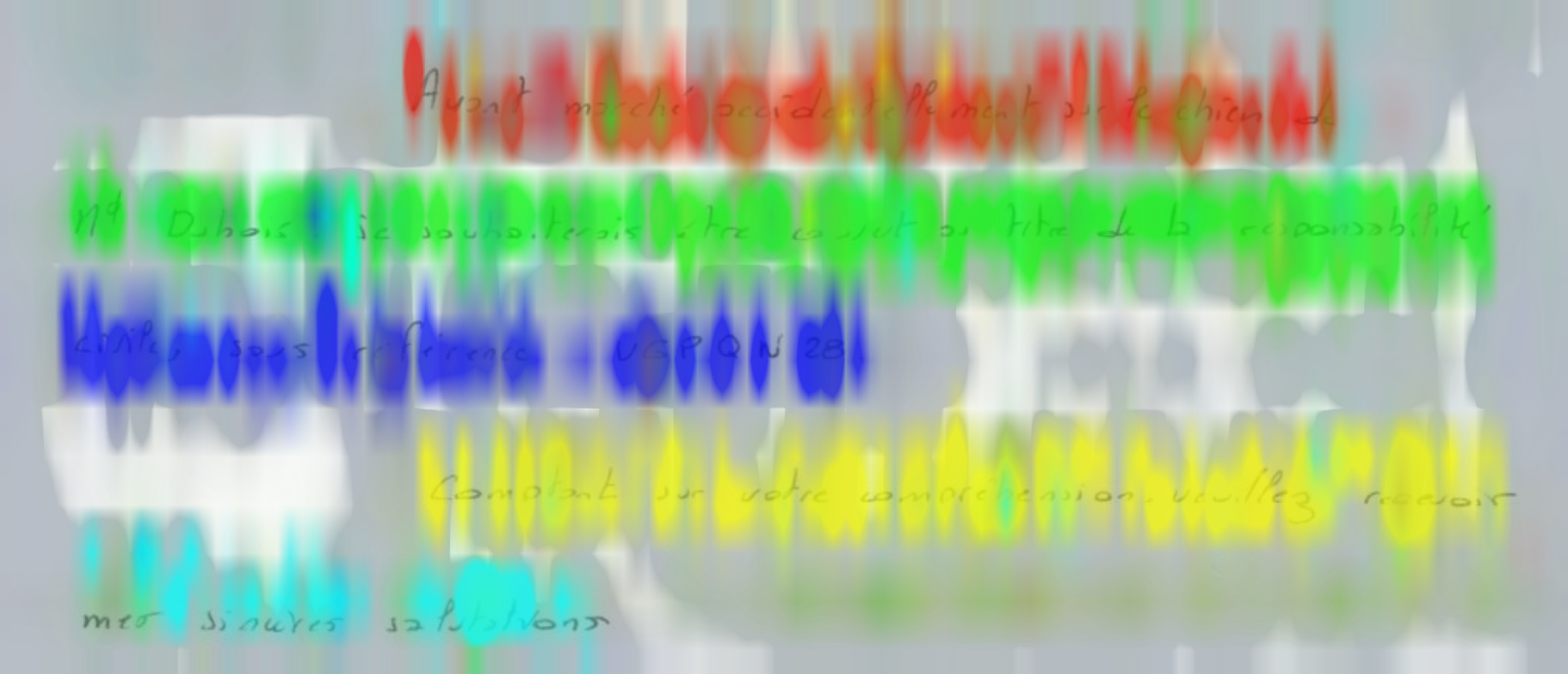}
        \caption{RIMES-2011 test set example.}
    \end{subfigure}
    \\[0.2cm]
    \begin{subfigure}[c]{0.45\textwidth}
        \centering
        \includegraphics[width=\textwidth, frame]{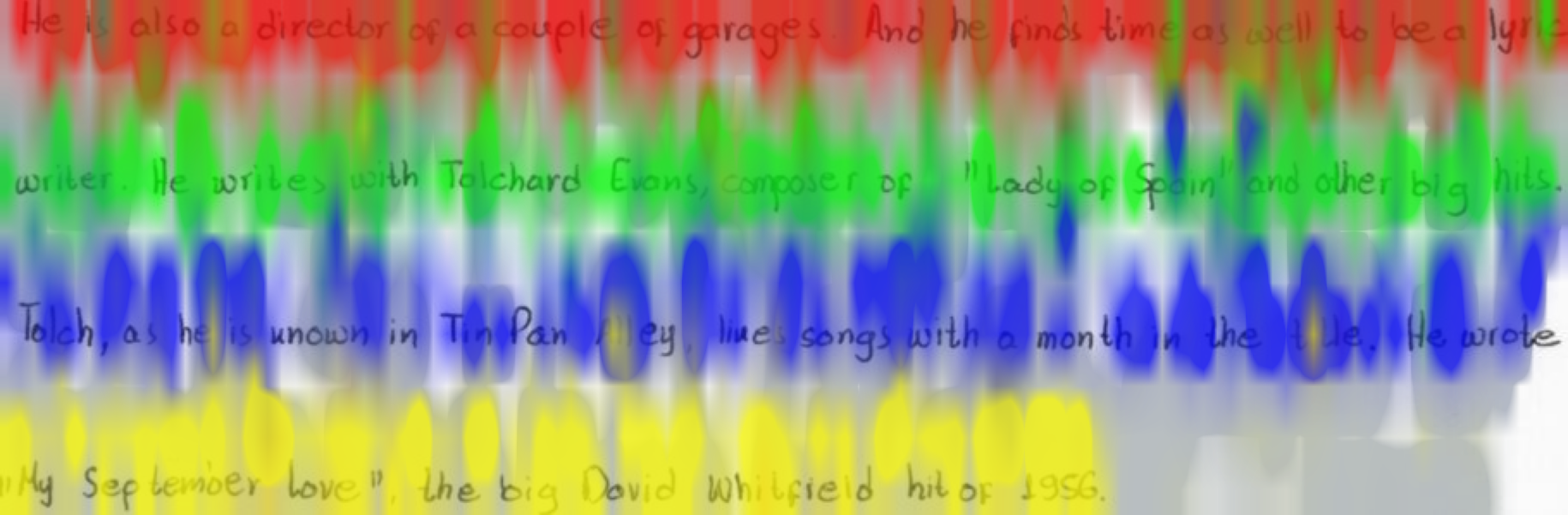}
        \caption{IAM test set example.}
    \end{subfigure}
    \caption{Visualization of the attention weights: all queries of the same line are displayed with the same color. Gray corresponds to queries that predicted only blank tokens.}
    \label{fig:visualization}
\end{figure}

Figure \ref{fig:visualization} shows the last-layer cross-attention weights of the line queries on two test samples. The attention maps corresponding to the $N_\text{q}$  queries of the same line are summed element-wise and associated with a specific color. In this way, text lines 1 to 5 are associated with red, green, blue, yellow, and cyan, respectively. Queries predicting only blanks are shown in gray. For readability, the magnitude of the attention weights is encoded by the color intensity, with maximum intensity reached for a weight of 0.2.
Qualitatively, the attention aligns well with the predicted lines, acting as an implicit line segmentation, and blank queries focus mainly on non-textual areas.
Per-line maps are provided in the supplementary material (Appendix \ref{S-appendix:visualization}).

\section{Conclusion}
We proposed \modelns{}, a non-autoregressive decoding strategy for handwritten paragraph recognition, based on a fixed set of line-level queries, a transformer decoder and line-level CTC supervision. Trained under identical conditions on six datasets, it improves the average CER over CTC-based approaches, while being 19 to 172 times faster than the autoregressive approaches. While offering a favorable trade-off, it remains less accurate than DAN and about three times slower than SPAN. 
We showed that the proposed framework transfers well without dataset-specific hyperparameter tuning: they were selected on two datasets, then transferred unchanged to four other datasets. 
Limitations include: 1) a fixed budget of $N_\text{l}$ lines and $N_\text{q}\cdot N_\text{p}$ characters per line, with a decoding cost that is constant whatever the number of lines to recognize; 2) the rest of the paragraph is lost when a line is wrongly predicted as blank; this was rare in our experiments (0.63\% on average), but it can be costly when it occurs.
3) a fragile optimization, which requires the auxiliary loss and the query curriculum to converge, although the resulting configuration works on six diverse datasets without tuning.
Page-level recognition, with many more lines and multi-column layouts, remains to be evaluated.


\section*{Acknowledgments}
This work was granted access to the HPC resources of IDRIS under the allocation 2025-AD011012155R4 made by GENCI. 
Experiments presented in this paper were also carried out using Grid5000, one of the precursor infrastructures of the SLICES-FR testbed, operated by a scientific interest group including 14 major French academic institutes and Universities (see https://slices-fr.eu/)

\bibliographystyle{named}
\bibliography{references}

\ifarxiv
  \clearpage
  \appendix
\twocolumn[{\centering\Large\bfseries Appendix\par\vspace{1.5em}}]
  \counterwithin{figure}{section}
  \counterwithin{table}{section}
\section{Information about the datasets}
\label{S-appendix:datasets}

To provide a robust evaluation, we selected a set of six paragraph-level datasets with various features in terms of number of training samples, average number of lines and characters per line, language, and period: BRESSAY \cite{BRESSAY}, CASIA-2 \cite{CASIA}, Esposalles \cite{ESPOSALLES}, IAM \cite{IAM}, READ-2016 \cite{READ2016}, and RIMES-2011 \cite{RIMES2011}. Dataset-specific information is reported in Table \ref{S-tab:datasets}: mean and maximum values are given for the test sets. 
As one can notice, the average number of lines per paragraph varies a lot, from 3.0 for Esposalles up to 10.3 for CASIA-2. Also, BRESSAY has the longest lines with 86.9 characters per line on average, while READ-2016 lines contain only 19.6 characters on average. The Chinese CASIA-2 dataset stands out for the size of its character set, which contains 2,677 characters, far more than the character sets for Latin-based languages, which typically contain around 100 characters. The maximum number of lines per paragraph (23, READ-2016) is below $N_\text{l} = 25$. For CTC, a line of $l_i$ characters needs at least $l_i + r$ output slots, where $r$ is the number of consecutive repeated characters (a blank must separate them). Among all sets, the longest line requires at most 190 such slots for BRESSAY, which is below $N_\text{q} \cdot N_\text{p} = 200$, so every line can be aligned.
We used the standard split for each dataset, which corresponds to that of \cite{MetaDAN}, but at paragraph-level instead of page level: the paragraphs of a given page remain in the same original split.

\begin{table*}[!t]
    \centering
    \caption{Detailed features of evaluated datasets (paragraph level).}
    \resizebox{\textwidth}{!}{
    \begin{tabular}{l|c|c|c|c|c c |c c|c|c}
    \toprule
     \multirow{2}{*}{Dataset} & \multirow{2}{*}{Train} & \multirow{2}{*}{Val} & \multirow{2}{*}{Test} & Charset & \multicolumn{2}{c|}{\# lines} &  \multicolumn{2}{c|}{\# char / line} & \multirow{2}{*}{Language} & \multirow{2}{*}{Period} \\
    & & & & size & Mean & Max & Mean & Max & & \\
    \midrule    
        BRESSAY & 2,735 & 645 & 834 & 108 & 7.1 & 13& 86.9 & 152 & Portuguese & 21\textsuperscript{st} \\  
        CASIA-2  & 3,600 & 475 & 1,015 & 2,677 & 10.3 & 20 & 25.7 & 47 & Chinese & 21\textsuperscript{st} \\ 
        Esposalles  & 731 & 237 & 253 & 62 & 3.0 & 4 & 56.8 & 80 & Catalan &  17\textsuperscript{th} \\
        IAM  & 747 & 116 & 336 & 80 & 8.7 & 13 & 41.8& 87 & English & 20\textsuperscript{th}-21\textsuperscript{st} \\
        READ-2016 & 1,602 & 182 & 199 & 87 & 5.7 & 23 & 19.6 & 33 & German & 15\textsuperscript{th}-19\textsuperscript{th} \\
        RIMES-2011 & 1,401 & 99 & 100 & 98 & 7.8 & 18 & 45.2 & 96 & French & 21\textsuperscript{st} \\
    \bottomrule
    \end{tabular}
    }
    \label{S-tab:datasets}
\end{table*}

A paragraph image example for each dataset is given in Figure \ref{S-fig:data}. Esposalles and READ-2016 exhibit a colored, noisy background due to bleed-through, and involve historical handwriting. However, Esposalles is a single-writer dataset, which reduces its style variability.

\begin{figure*}[!t]
    \centering
    \begin{subfigure}[c]{0.45\textwidth}
        \centering
        \includegraphics[width=\textwidth,frame]{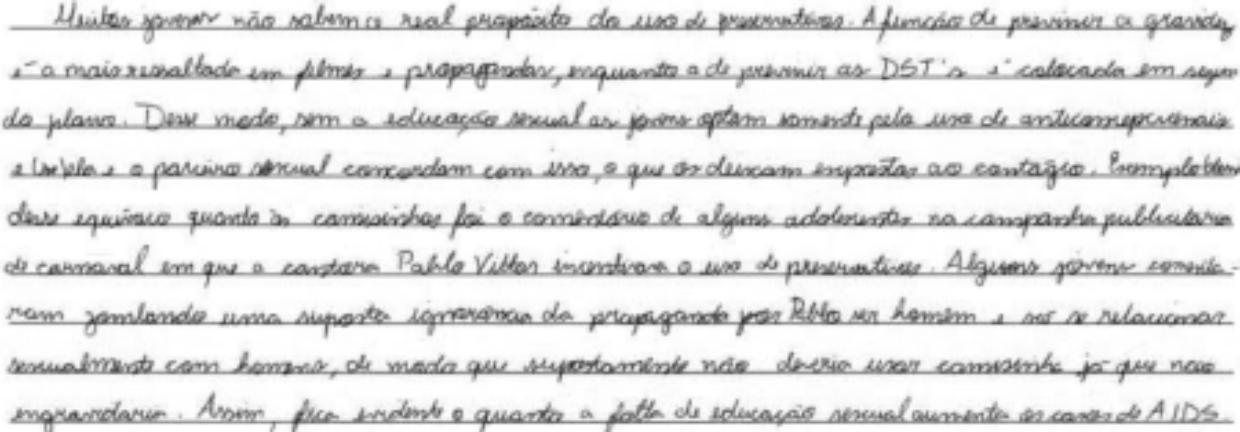}
        \caption{BRESSAY}
    \end{subfigure}   
    ~ 
    \begin{subfigure}[c]{0.45\textwidth}
        \centering
        \includegraphics[width=\textwidth,frame]{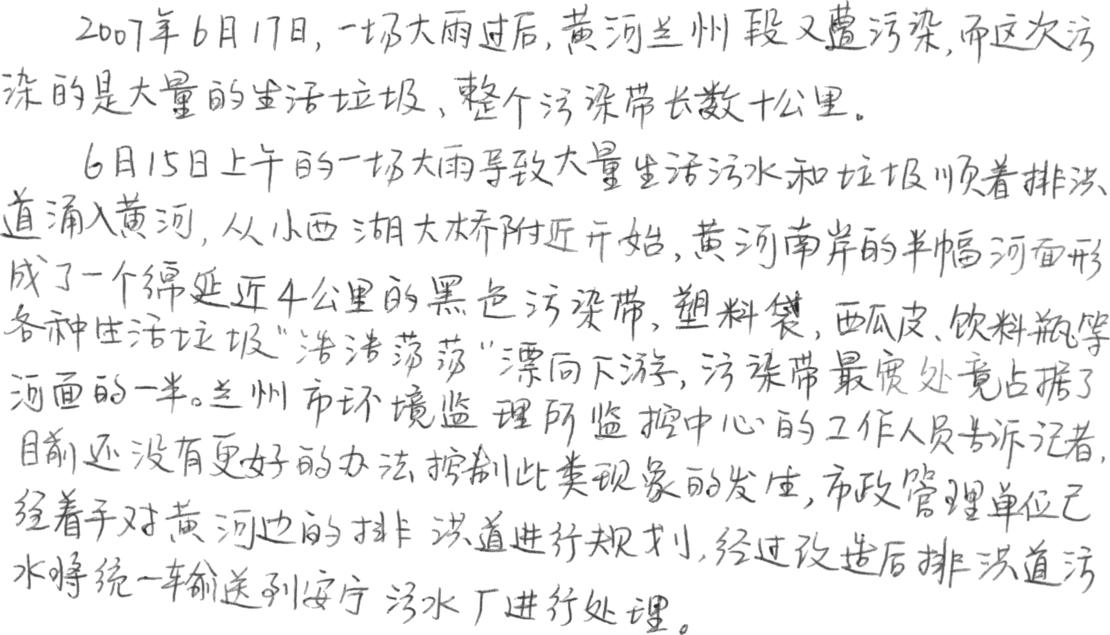}
        \caption{CASIA-2}
    \end{subfigure}
    \\[0.5cm]
    \begin{subfigure}[c]{0.45\textwidth}
        \centering
        \includegraphics[width=\textwidth,frame]{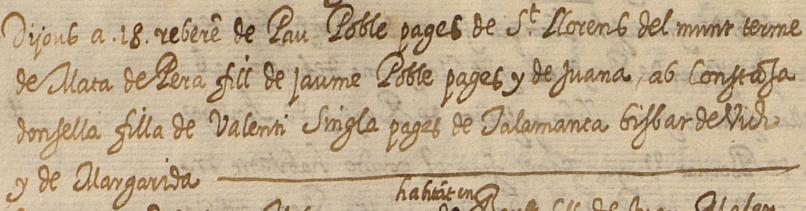}
        \caption{Esposalles}
    \end{subfigure}   
    ~ 
    \begin{subfigure}[c]{0.45\textwidth}
        \centering
        \includegraphics[width=\textwidth,frame]{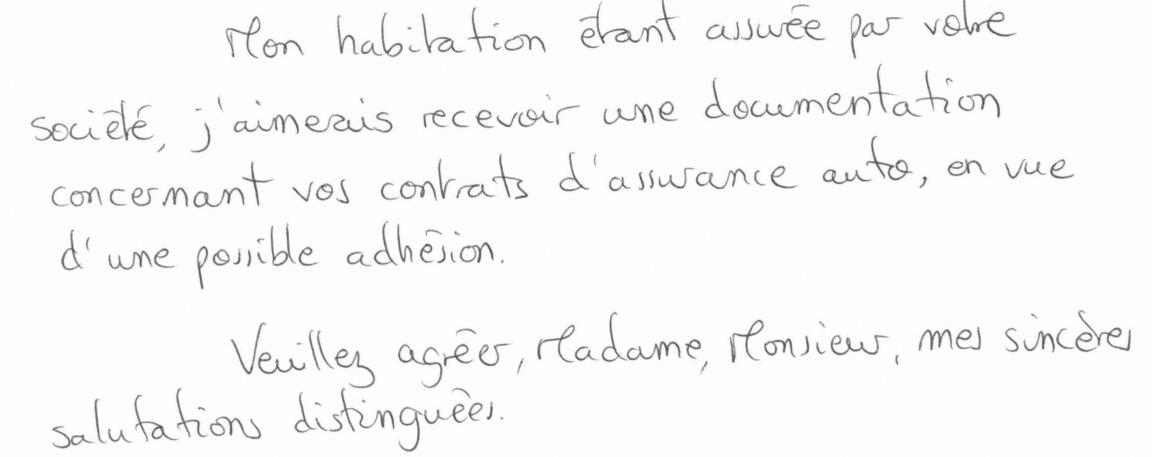}
        \caption{RIMES-2011}
    \end{subfigure}  
    \\[0.5cm]
    \begin{subfigure}[c]{0.45\textwidth}
        \centering
        \includegraphics[width=0.7\textwidth,frame]{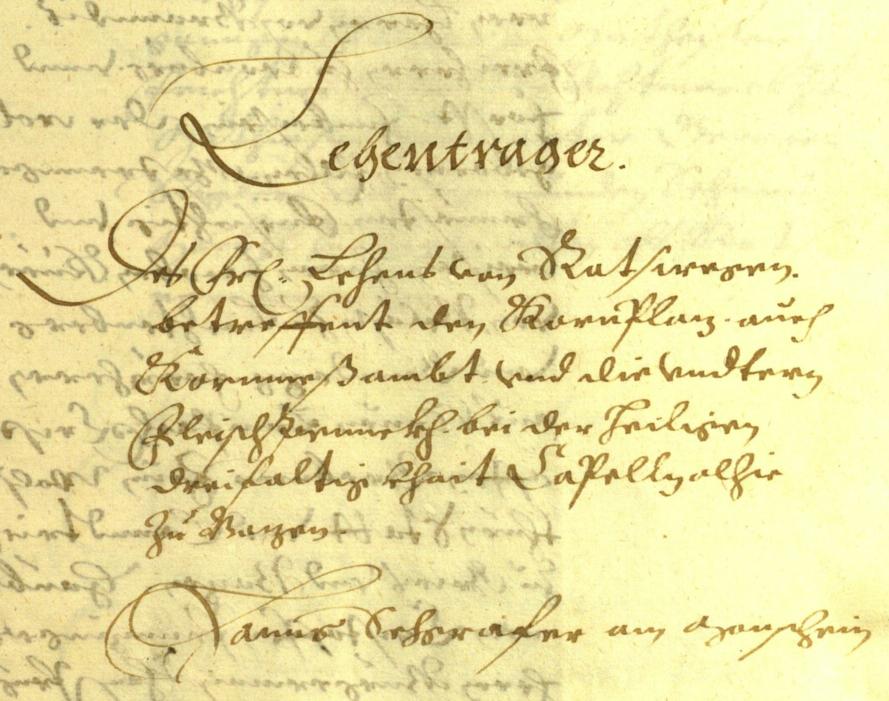}
        \caption{READ-2016}
    \end{subfigure}   
    ~ 
    \begin{subfigure}[c]{0.45\textwidth}
        \centering
        \includegraphics[width=0.8\textwidth,frame]{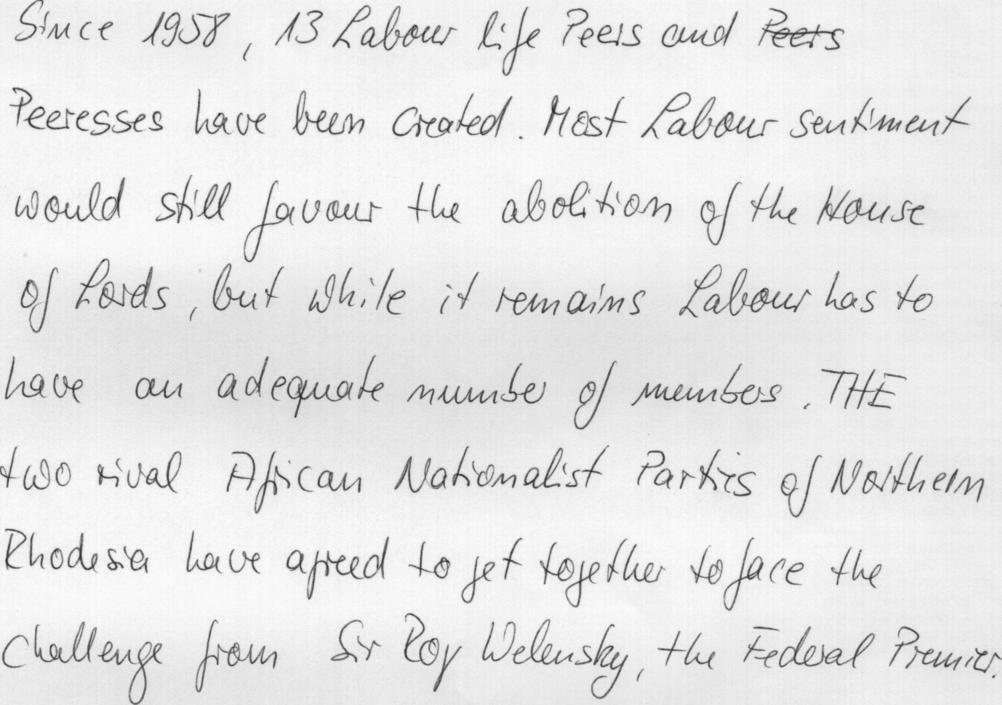}
        \caption{IAM}
    \end{subfigure}   

    \caption{Examples of dataset images.}
    \label{S-fig:data}
\end{figure*}


\section{Comparison with state-of-the-art approaches}

\subsection{Full Benchmark Results}
\label{S-appendix:sota-full}
\begin{table*}[!t]
    \caption{Comparative study of state-of-the-art approaches from diverse perspectives: character error rate, throughput, average GPU memory usage, number of floating-point operations, and number of parameters. Computations are performed on the test sets using a single Nvidia H100 GPU and a mini-batch size of 1.}
    \label{S-tab:radar-details}
    \begin{tabular}{l c c c c c c c}
        \toprule
        & BRESSAY & CASIA-2 & Esposalles & IAM & READ-2016 & RIMES-2011 & Avg \\
        \midrule
        \textit{CER (\%)} $\downarrow$\\
        SPAN & 5.03 & 10.21 & 1.10 & 6.82 & 9.10 & 6.95 & 6.54 \\
        VAN & 5.26 & 1.92 & 5.21 & 3.98 & 4.45 & 1.53 & 3.73 \\
        DAN & \textbf{2.39} & \textbf{0.65} & \textbf{0.35} & \textbf{3.65} & \textbf{2.88} & \textbf{1.34} & \textbf{1.88} \\
        Faster-DAN & \underline{2.55} & \underline{1.38} & 1.99 & \underline{3.76} & 3.75 & \underline{1.50} & 2.49 \\
        Meta-DAN & 3.22 & 1.99 & 0.52 & 4.60 & 4.18 & 1.58 & 2.68 \\
        \modelns{} (ours) & 3.24 & 1.48 & \underline{0.38} & 3.98 & \underline{3.70} & 1.82 & \underline{2.43} \\
        \midrule
        \textit{WER (\%)} $\downarrow$\\
        SPAN & 14.65 & \xmark & 2.74 & 18.17 & 25.63 & 14.40 & 15.12 \\
        VAN & 17.03 & \xmark & 8.37 & 13.29 & 15.52 & 5.51 & 11.94 \\
        DAN & \textbf{7.99} & \xmark & \textbf{1.59} & \textbf{12.01} & \textbf{12.71} & \textbf{4.63} & \textbf{7.79} \\
        Faster-DAN & \underline{8.66} & \xmark & 7.07 & \underline{12.30} & \underline{14.21} & \underline{4.73} & \underline{9.39} \\
        Meta-DAN & 11.45 & \xmark & 1.92 & 14.85 & 17.48 & 5.95 & 10.33 \\
        \modelns{}  (ours) & 11.84 & \xmark & \underline{1.60} & 13.15 & 15.32 & 6.30 & 9.64 \\
        \midrule
        \textit{Throughput (img/s)} $\uparrow$\\
        SPAN & \textbf{57.45} & \textbf{57.38} & \textbf{63.25} & \textbf{58.40} & \textbf{63.59} &\textbf{ 61.62} & \textbf{60.28} \\
        VAN & 15.92 & 10.28 & \underline{24.75} & 13.43 & 18.88 & 15.66 & 16.49 \\
        DAN & 0.05 & 0.11 & 0.17 & 0.08 & 0.24 & 0.08 & 0.12 \\
        Faster-DAN & 0.27 & 0.59 & 0.43 & 0.47 & 1.22 & 0.32 & 0.55 \\
        Meta-DAN & 0.39 & 0.96 & 1.41 & 0.75 & 2.18 & 0.66 & 1.06 \\
        \modelns{} (ours) & \underline{19.41} & \underline{21.65} & 22.62 & \underline{19.28} & \underline{20.32} & \underline{20.60} & \underline{20.65} \\
        \midrule
        \textit{GPU memory (GB)} $\downarrow$\\
        SPAN & \textbf{0.48} & \underline{0.88} & \textbf{0.31} & \textbf{0.65} & \textbf{0.36} & \textbf{0.61} & \textbf{0.55} \\
        VAN & \underline{0.51} &\textbf{ 0.73} & \underline{0.35} & \underline{0.69} & \underline{0.40} & \underline{0.65} & \underline{0.56} \\
        DAN & 1.09 & 1.31 & 0.93 & 1.27 & 0.98 & 1.22 & 1.13 \\
        Faster-DAN & 1.08 & 1.30 & 0.91 & 1.25 & 0.96 & 1.21 & 1.12 \\
        Meta-DAN & 1.09 & 1.35 & 0.93 & 1.27 & 0.98 & 1.23 & 1.14 \\
        \modelns{} (ours) & 1.08 & 1.30 & 0.91 & 1.25 & 0.98 & 1.21 & 1.12 \\
        \midrule
        \textit{TFLOP} $\downarrow$\\
        SPAN & \underline{0.30} & \underline{0.64} & \textbf{0.10} & \textbf{0.50} & \textbf{0.15} & \textbf{0.45} & \underline{0.36} \\
        VAN & \textbf{0.29} & \textbf{0.54} & \textbf{0.10} & \textbf{0.50} & \textbf{0.15} & \textbf{0.45} & \textbf{0.34} \\
        DAN & 2.78 & 2.37 & 0.35 & 2.84 & 0.69 & 2.62 & 1.94 \\
        Faster-DAN & 0.75 & 0.83 & 0.20 & 0.89 & 0.22 & 0.87 & 0.63 \\
        Meta-DAN & 0.58 & 0.75 & 0.13 & 0.77 & 0.21 & 0.70 & 0.53 \\
        \modelns{} (ours) & 0.40 & 0.68 & 0.19 & 0.64 & 0.24 & 0.58 & 0.45 \\
        \midrule
        \textit{Parameters (M)} $\downarrow$\\
        SPAN & \textbf{18.33}& 34.94 & \textbf{18.03} & \textbf{18.15} & \textbf{18.21} & \textbf{18.26} & \underline{20.99} \\
        VAN & \underline{18.64} & \textbf{19.31} & \underline{18.63} & \underline{18.64} & \underline{18.64} & \underline{18.64} & \textbf{18.75 }\\
        DAN & 22.96 & \underline{24.29} & 22.93 & 22.94 & 22.95 & 22.95 & 23.17 \\
        Faster-DAN & 22.96 & \underline{24.29} & 22.93 & 22.94 & 22.95 & 22.95 & 23.17 \\
        Meta-DAN & 23.07 & 27.07 & 23.00 & 23.03 & 23.04 & 23.06 & 23.71 \\
        \modelns{} (ours) & 22.95 & \underline{24.29} & 22.93 & 22.94 & 22.94 & 22.95 & 23.17 \\
        \bottomrule
    \end{tabular}
\end{table*}

Table \ref{S-tab:radar-details} provides the detailed results for each model and each dataset underlying Figure~\ref{fig:tradeoff-diagram}. Both Character Error Rate (CER) and Word Error Rate (WER) metrics have been included to provide a more comprehensive comparison. 
Given that the input images are of variable sizes, the metrics are averaged for the images of the test sets. Autoregressive baselines use key-value caching strategy to avoid redundant computation. To exclude cuDNN autotuning overhead from the timings, which varies with input size, a full warm-up pass over the test set is performed before measurement.

\modelns{} offers a good compromise between recognition accuracy and inference speed. It reaches the second-best average CER (2.43\%) and the third-best average WER (9.64\%), at 20.65 images per second. It trails DAN, the most accurate model (CER 1.88\%, WER 7.79\%), by 0.55 CER points, but is 172 times faster. Compared with Faster-DAN (CER 2.49\%, WER 9.39\%), \modelns{} is 37 times faster and has a slightly lower average CER, but a higher average WER. The CER ranking is otherwise consistent with the WER ranking: DAN is the best on every dataset and SPAN the worst (CER 6.54\%, WER 15.12\%) on average, while \modelns{} improves over Meta-DAN, VAN and SPAN. The WER is not reported for CASIA-2 (\xmark) since Chinese text has no word delimiters; the average WER is therefore computed over the five other datasets. Faster-DAN obtains a lower CER than \modelns{} on four of the six datasets and a lower WER on four of the five; the average CER advantage of \modelns{} mostly comes from Esposalles, where Faster-DAN obtains a much higher error rate (CER 1.99\%, WER 7.07\%).

The model ranking in terms of throughput is very consistent from one dataset to another: SPAN, \modelns{}, VAN, Meta-DAN, Faster-DAN, DAN. The only exception is for the Esposalles dataset for which  VAN and \modelns{} are swapped. Indeed, while \modelns{} processes a fixed number of queries, leading to a nearly constant throughput across datasets, the number of decoding iterations for VAN is linked to the number of predicted lines, and Esposalles has the fewest lines per paragraph.
For the GPU memory usage, the required amount is on average about twice as high for the transformer-based approaches as for SPAN and VAN, with very near values among the two sets of models. The number of floating-point operations is sensitive to more factors: while transformer-based approaches require more computation, this is reduced thanks to the parallelization mechanisms and multi-token prediction of Faster-DAN, Meta-DAN, and \modelns{}.

\begin{table*}[ht!]
    \centering
    \caption{CER differences between \modelns{} and each baseline, in percentage points (negative values favor \modelns{}), with 95\% paired bootstrap confidence intervals (not adjusted for multiple comparisons) and paired permutation test $p$-values (Holm-corrected per dataset). $\dagger$/$\ddagger$: \modelns{} is significantly better/worse ($\alpha=0.05$).}
    \label{S-tab:significance}
    \begin{tabular}{l c c c c c c}
        \toprule
        Dataset & BRESSAY & CASIA-2 & Esposalles & IAM & READ-2016 & RIMES-2011 \\
        \# samples & 199 & 1015 & 25 & 336 & 50 & 100 \\
        \midrule
        Faster-DAN & $+0.69^{\ddagger}$ & $+0.10$ & $-1.62^{\dagger}$ & $+0.22$ & $-0.06$ & $+0.32$ \\
         & {\scriptsize $[+0.51, +0.87]$} & {\scriptsize $[-0.03, +0.24]$} & {\scriptsize $[-2.28, -1.10]$} & {\scriptsize $[+0.01, +0.43]$} & {\scriptsize $[-0.59, +0.48]$} & {\scriptsize $[-0.30, +0.97]$} \\
         & {\scriptsize $p<0.001$} & {\scriptsize $p=0.146$} & {\scriptsize $p<0.001$} & {\scriptsize $p=0.081$} & {\scriptsize $p=0.980$} & {\scriptsize $p=0.982$} \\
        \addlinespace
        Meta-DAN & $+0.02$ & $-0.51^{\dagger}$ & $-0.14^{\dagger}$ & $-0.63^{\dagger}$ & $-0.48$ & $+0.24$ \\
         & {\scriptsize $[-0.06, +0.12]$} & {\scriptsize $[-0.68, -0.35]$} & {\scriptsize $[-0.29, -0.04]$} & {\scriptsize $[-0.99, -0.35]$} & {\scriptsize $[-0.91, -0.02]$} & {\scriptsize $[-0.09, +0.78]$} \\
         & {\scriptsize $p=0.628$} & {\scriptsize $p<0.001$} & {\scriptsize $p=0.002$} & {\scriptsize $p<0.001$} & {\scriptsize $p=0.131$} & {\scriptsize $p=0.982$} \\
        \addlinespace
        VAN & $-2.02^{\dagger}$ & $-0.44^{\dagger}$ & $-4.83^{\dagger}$ & $-0.01$ & $-0.76$ & $+0.29$ \\
         & {\scriptsize $[-2.50, -1.62]$} & {\scriptsize $[-0.71, -0.20]$} & {\scriptsize $[-7.70, -2.45]$} & {\scriptsize $[-0.12, +0.12]$} & {\scriptsize $[-2.57, +0.58]$} & {\scriptsize $[-0.10, +0.86]$} \\
         & {\scriptsize $p<0.001$} & {\scriptsize $p<0.001$} & {\scriptsize $p<0.001$} & {\scriptsize $p=0.944$} & {\scriptsize $p=0.980$} & {\scriptsize $p=0.982$} \\
        \addlinespace
        SPAN & $-1.79^{\dagger}$ & $-8.73^{\dagger}$ & $-0.72^{\dagger}$ & $-2.84^{\dagger}$ & $-5.40^{\dagger}$ & $-5.13^{\dagger}$ \\
         & {\scriptsize $[-2.14, -1.46]$} & {\scriptsize $[-9.29, -8.19]$} & {\scriptsize $[-1.38, -0.20]$} & {\scriptsize $[-3.23, -2.46]$} & {\scriptsize $[-6.79, -4.12]$} & {\scriptsize $[-6.72, -3.64]$} \\
         & {\scriptsize $p<0.001$} & {\scriptsize $p<0.001$} & {\scriptsize $p=0.002$} & {\scriptsize $p<0.001$} & {\scriptsize $p<0.001$} & {\scriptsize $p<0.001$} \\
        \addlinespace
        DAN & $+0.85^{\ddagger}$ & $+0.83^{\ddagger}$ & $+0.03$ & $+0.33^{\ddagger}$ & $+0.82^{\ddagger}$ & $+0.48^{\ddagger}$ \\
         & {\scriptsize $[+0.73, +0.98]$} & {\scriptsize $[+0.69, +0.98]$} & {\scriptsize $[-0.03, +0.11]$} & {\scriptsize $[+0.18, +0.51]$} & {\scriptsize $[+0.47, +1.22]$} & {\scriptsize $[+0.22, +0.84]$} \\
         & {\scriptsize $p<0.001$} & {\scriptsize $p<0.001$} & {\scriptsize $p=0.506$} & {\scriptsize $p<0.001$} & {\scriptsize $p<0.001$} & {\scriptsize $p<0.001$} \\
        \bottomrule
    \end{tabular}
\end{table*}

The number of parameters is the least discriminative point as all models share the same order of magnitude, from 18.75M for the VAN up to 23.71M for the Meta-DAN. Indeed, for a fair comparison, they were all built upon the same encoder, so only the decoder can influence this number. For a given architecture, the inter-dataset variability is only due to the size of the character set, impacting the size of the last prediction layer. The decoders of DAN, Faster-DAN, Meta-DAN, and \modelns{} are based on the same transformer decoder architecture. The main variations occur due to multiple prediction heads and trainable queries. The decoder of VAN is smaller, with a single LSTM layer and a single convolutional layer with kernel $1 \times 1$. SPAN generally involves fewer parameters (5 out of 6 datasets), but is more sensitive to the charset size. Indeed, its decoder is made up of a single convolutional layer with a kernel size of $5 \times 5$. As a result, its average number of parameters is pushed up by the CASIA-2 experiment whose convolutional layer involves $5 \times 5 \times 256 \times 2{,}677 \simeq 17.1$M parameters (hidden dimension of 256 and 2,677 characters).

\subsection{Statistical significance of CER differences}
\label{S-appendix:stats}

Table~\ref{S-tab:significance} reports the CER difference between \modelns{} and each baseline. Over the 30 comparisons, \modelns{} is significantly better in 13, significantly worse in 6, and not significantly different in 11.

\paragraph{Protocol.}
$p$-values come from paired sign-flip permutation tests (10,000 permutations) with Holm correction over the five baselines of each dataset. Confidence intervals are paired bootstrap intervals, not adjusted, and may exclude zero for non-significant differences. Each model was trained once, so these tests account for test-set sampling variability but not for variability across training runs. Paragraphs from the same page are aggregated into a single sample. Datasets with few pages (Esposalles, READ-2016) give low power, and a non-significant result should not be read as equivalence. No correction is applied across datasets.

\paragraph{Analysis.} 
\modelns{} is significantly better than SPAN on all six datasets, and than VAN and Meta-DAN on three datasets each. Against Faster-DAN, it is worse on BRESSAY ($+0.69$) and better on Esposalles ($-1.62$), with no significant difference on the four other datasets. DAN is significantly more accurate on five datasets, with gaps from $0.33$ to $0.85$ points, and not significantly different on Esposalles. Non-significant results are of two kinds: narrow intervals close to zero (Meta-DAN on BRESSAY, VAN on IAM, DAN on Esposalles) indicate very similar CERs, whereas wide intervals (READ-2016 and RIMES-2011, with 50 and 100 pages) mostly reflect a lack of power, so that no conclusion can be drawn. Two cases are borderline: Faster-DAN on IAM ($p=0.081$) and Meta-DAN on READ-2016 ($p=0.131$) have intervals that barely exclude zero but are not significant after Holm correction, since the intervals are not adjusted.

\subsection{Line Counting Analysis}
\label{S-appendix:line-counting}

\begin{figure*}[!t]
    \centering
    \includegraphics[width=0.8\textwidth]{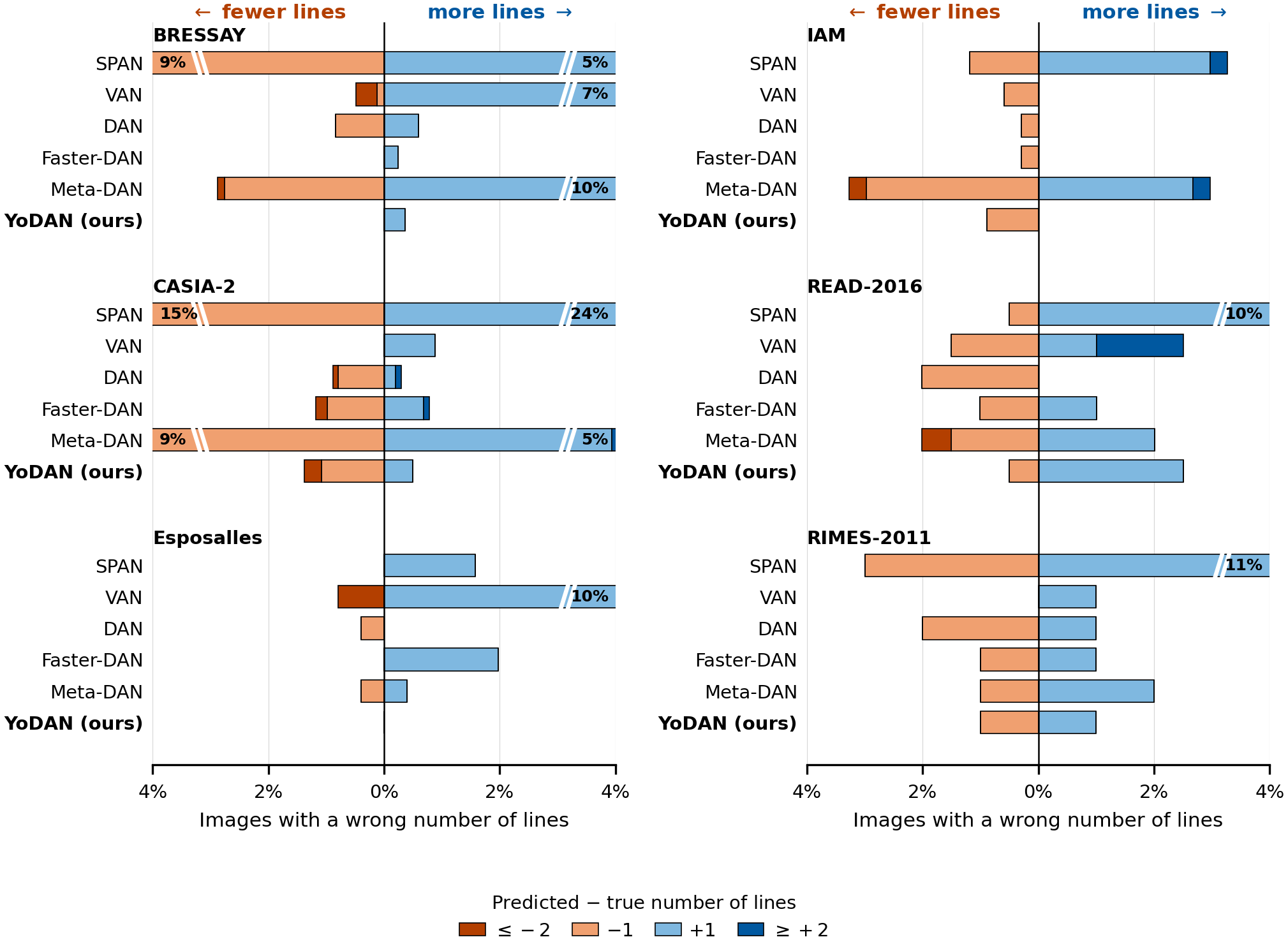}
    \caption{Percentage of test images whose predicted number of lines differs from the ground truth, per dataset (exact matches omitted). For each dataset, the left side indicates fewer lines than the ground truth, while the right side indicates more lines. Bars exceeding 4\% are truncated and labeled with their value.}
    \label{S-fig:line-diff}
\end{figure*}

We also compare the predicted and ground-truth numbers of lines for each model.
Figure~\ref{S-fig:line-diff} details these errors for each dataset and shows that the failure modes depend on both the model and the dataset. 
SPAN is the most affected, especially on CASIA-2: 24.43\% of images have extra and 14.88\% of images have missing lines. This is likely due to its concatenation of the feature rows into a single sequence, which can mix, split or merge text lines.
Meta-DAN also errs in both directions depending on the dataset: it mostly adds lines on BRESSAY (9.59\%) and stops early on CASIA-2 (9.36\%). 
VAN tends to predict too many lines, while DAN errors are mostly premature stops, up to 2.01\% on READ-2016 and 2.00\% on RIMES-2011. Faster-DAN duplicates lines on Esposalles (1.98\%), which is consistent with its higher CER on this dataset (1.99\%). 
\modelns{} predicts the exact number of lines for all the images of Esposalles and for at least 98.00\% of the images on every dataset except for READ-2016 (96.98\%). Its missing lines occur on four datasets only, with at most 1.38\% on CASIA-2 (14 of 1,015 images), the dataset with the most lines per paragraph on average. Errors of two lines or more only occur on this dataset (0.30\%). 

As shown in Table~\ref{tab:line-count}, averaged over the six datasets, \modelns{}, DAN and Faster-DAN reach similar exact-match line counts (98.64\%, 98.61\%, and 98.58\%, respectively). VAN, Meta-DAN and SPAN predict a wrong number of lines more often, with only 95.75\%, 93.21\%, and 86.15\% exact counts.

\section{Scaling up the encoder}
\label{S-appendix:encoder}

\begin{figure*}[!t]
    \centering
    \begin{subfigure}[c]{\textwidth}
        \centering
        \includegraphics[width=0.8\linewidth]{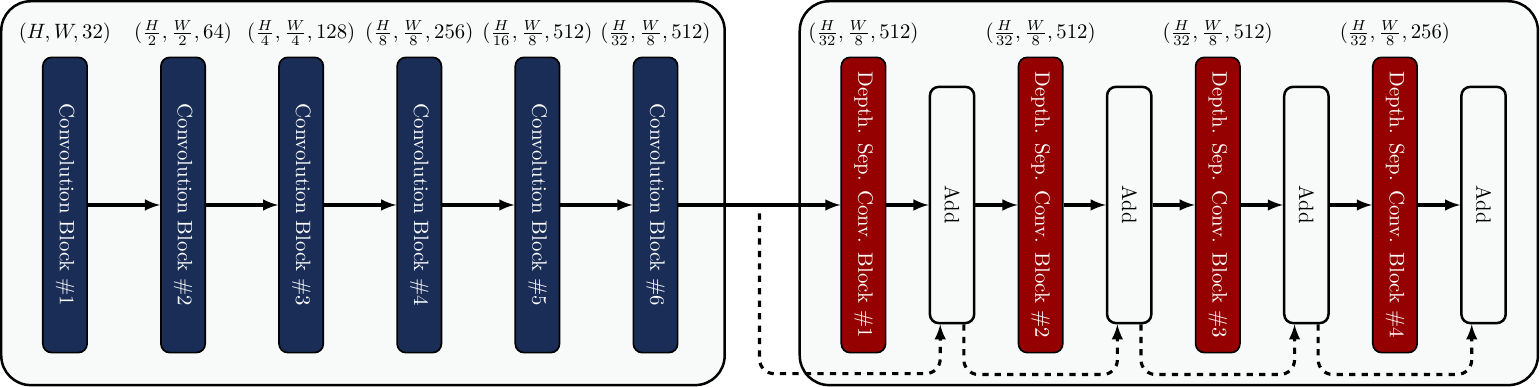}
        \caption{Original FCN-256 encoder from \cite{MetaDAN}.}
    \end{subfigure}
    \\[0.25cm]
    \begin{subfigure}[c]{\textwidth}
        \centering
        \includegraphics[width=\linewidth]{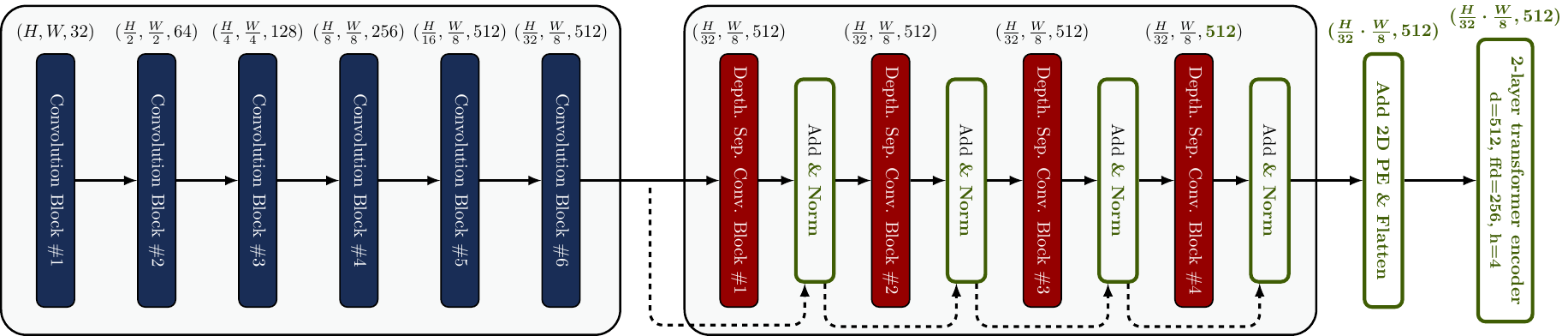}
        \caption{Proposed enhanced encoder FCN-TR-512, with larger hidden dimension (512), additional transformer encoder layers, and normalization after residual connections. Modifications are shown in green.}
    \end{subfigure}
    \caption{Visualization of the architecture of FCN-256 and FCN-TR-512 encoders.}
    \label{S-fig:encoder-archi}
\end{figure*}

\begin{table*}[!t]
    \centering
    \caption{Ablation study for the FCN-TR-512 encoder. CER(\%) is given for IAM and CASIA-2 test sets ($N_\text{q}=100, N_\text{p}=2$).}
    \label{S-tab:ablation-encoder}
    \begin{tabular}{l c c c c c}
        \toprule
        \multirow{2}{*}{Encoder model} & \multirow{2}{*}{Backbone} & Hidden  &  Norm. after & \multirow{2}{*}{IAM} & \multirow{2}{*}{CASIA-2}\\
        & & dimension & residual &  &  \\
        \midrule 
        (1) FCN-256 (baseline) & FCN & 256 & \xmark  & \textbf{3.98} & 1.48\\ 
        \midrule
        (2) & FCN & 512 & \xmark & 4.09 & \underline{1.33}\\ 
        \midrule
        (3) & FCN+Tr & 512 & \xmark &  4.04 & 1.40\\ 
        \midrule
        (4) FCN-TR-512 & FCN+Tr & 512 &\cmark &  \underline{3.99} & \textbf{1.19}\\      
        \bottomrule
    \end{tabular}
\end{table*}

We propose an enhanced version of the FCN-256 encoder (from \cite{MetaDAN}), named FCN-TR-512, to improve the recognition capabilities of the model, notably when dealing with large character sets; this is illustrated in Figure \ref{S-fig:encoder-archi}. The FCN-256 encoder is a Fully Convolutional Network (FCN) made up of a succession of 6 Convolution Blocks (CB) and 4 Depthwise Separable Convolution Blocks (DSCB). Each CB (and DSCB) involves three convolutions (or depthwise separable convolution, respectively) with $3 \times 3$ kernels, followed by a ReLU activation. It also includes mix dropout \cite{VAN} and instance normalization, which is applied after the second convolution of the block. 
While the CBs slowly decrease the latent representation resolution from $(H, W)$ down to $(H_\text{f}=\frac{H}{32}, W_\text{f}=\frac{W}{8})$, the DSCBs do not imply spatial dimension changes. Instead, residual connections are applied between consecutive DSCBs to improve gradient flow and multi-scale latent representations.

The proposed FCN-TR-512 encoder differs in three ways:
\begin{enumerate}
    \item To enhance the expressivity of the network, we increase the hidden dimension. Instead of reducing the hidden dimension in the last depthwise separable convolution of the last DSCB from 512 down to 256, we maintain that hidden dimension at 512. Accordingly, the decoder also increases its hidden dimension from 256 to 512.
    \item To enable global context modeling, we add two transformer encoder layers with hidden dimension $d=512$, feedforward dimension $\text{ffd}=256$ and $h=4$ attention heads. This implies moving the 2D positional encoding addition and flattening operation from the decoder to the encoder.
    \item To improve the training stability, we add layer normalizations after each residual connection. 
\end{enumerate}

It results in an increase in the number of parameters from 17.6M for the FCN-256 up to 20.8M for the FCN-TR-512. The decoder is also affected: for \modelns{} on IAM, it grows from 5.3M to 19.0M, representing a global increase from 22.9M to 39.8M for the whole network.

Table \ref{S-tab:ablation-encoder} shows the potential of the proposed FCN-TR-512 encoder by comparing (1) the baseline FCN-256 encoder with a version that (2) doubles the hidden dimension from 256 to 512, (3) adds a 2-layer transformer encoder on top of the encoder with the same hidden dimension (512), a feedforward dimension of 256 and 4 attention heads, and (4) includes normalization between the depthwise convolutional blocks of the FCN encoder.

As can be seen from (2), doubling the hidden dimension is only beneficial for the CASIA-2 dataset, lowering the CER from 1.48\% to 1.33\%. The introduction of the transformer encoder layers (3) becomes interesting when combined with the normalization strategy (4) to regularize the training, leading to the lowest CER for CASIA-2 (1.19\%), while maintaining a nearly constant CER for IAM (from 3.98\% to 3.99\%). 

When applied to the other four datasets, FCN-TR-512 helps on BRESSAY (from 3.24\% to 2.91\%), whose long lines (86.9 characters on average) give a low horizontal resolution per character, but it degrades READ-2016 (from 3.70\% to 4.38\%), whose lines are short (19.6 characters), and Esposalles (+0.17 point), with no such effect on RIMES-2011 (+0.02 points). We hypothesize that the added global context and higher latent dimension mainly benefit when sufficient real training images are available and for complex cases (long, dense lines and large character sets).

\section{Ablation study of the scheduler strategy}
\label{S-sec:scheduler}

\begin{table}[ht!]
    \centering
    \caption{Impact of the curriculum scheduler. The CER(\%) is given for the IAM and CASIA-2 test sets with the FCN-TR-512 encoder ($N_\text{q}=100, N_\text{p}=2$).}
    \label{S-tab:ablation-curriculum}
    \begin{tabular}{l c c}
        \toprule
          & IAM & CASIA-2\\
        \midrule 
        Linear (baseline, $\gamma=1$) & \textbf{3.99} & \textbf{1.19}\\
        Quadratic ($\gamma=2$)& 4.26 & 1.50\\
        Square-root ($\gamma=0.5$) & \underline{4.00} & \underline{1.20} \\
        \bottomrule
    \end{tabular}
\end{table}

Intuitively, we hypothesized that the model would benefit from having more training images during the early steps of the curriculum stage and fewer images at the end, with the idea that it is more difficult to switch from a 1-line image to a 2-line image than from a 24-line image to a 25-line image.
To test this, we evaluated quadratic ($\gamma=2$) and square-root ($\gamma=0.5$) schedulers for the maximum number of lines used for synthetic generation, based on Equation \ref{eq:scheduler}. Results are given in Table~\ref{S-tab:ablation-curriculum}.

Interestingly, the baseline linear scheduler ($\gamma=1$) is as effective as the square-root scheduler, with a CER difference of only 0.01 point on both datasets. The quadratic scheduler, which spends the most time on few-line paragraphs, results in a CER increase of 0.27 and 0.31 points for IAM and CASIA-2, respectively. These results do not support our initial hypothesis.


\section{Visualization} 
\label{S-appendix:visualization}

\begin{figure*}[!t]
    \centering    
    \begin{subfigure}[c]{0.45\textwidth}
        \centering
        \includegraphics[width=\textwidth, frame]{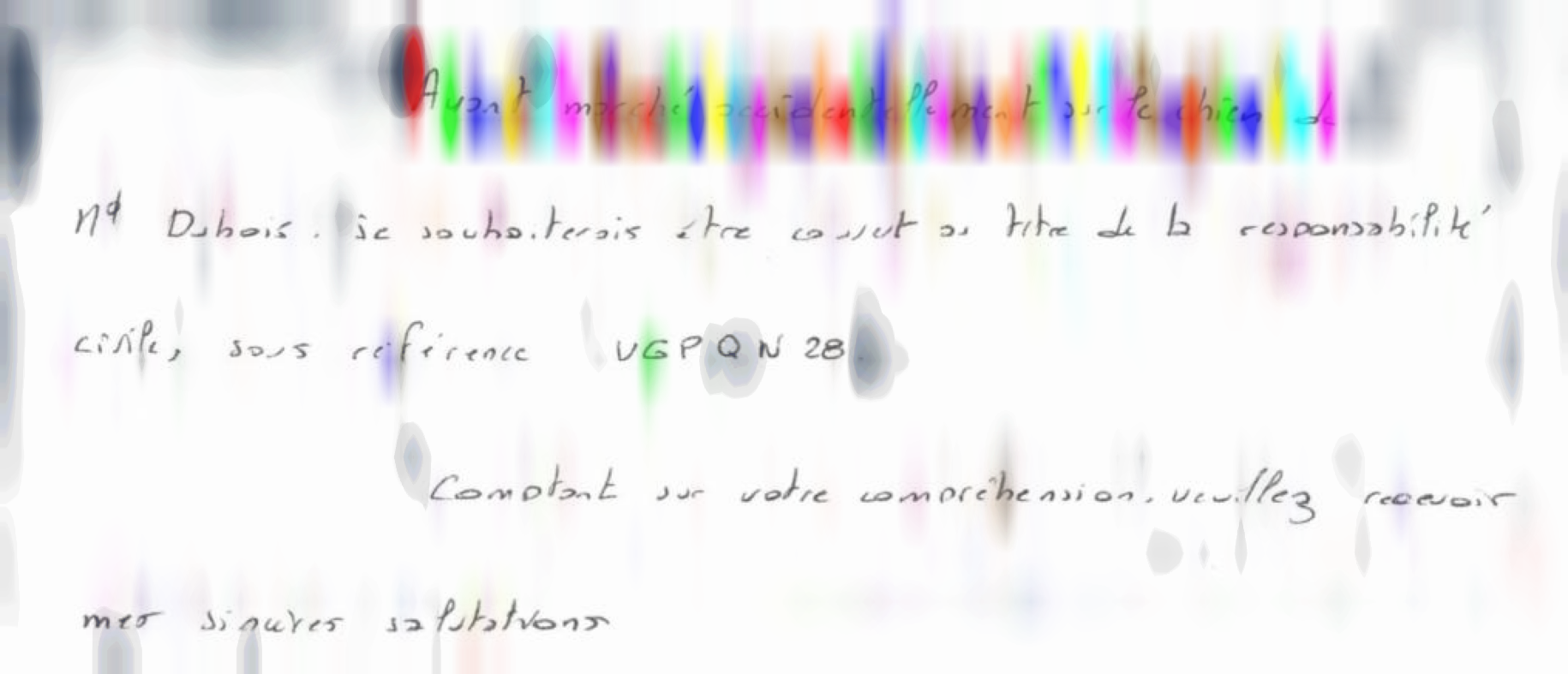}
    \end{subfigure}
    \hfill
    \begin{subfigure}[c]{0.45\textwidth}
        \centering
        \includegraphics[width=\textwidth, frame]{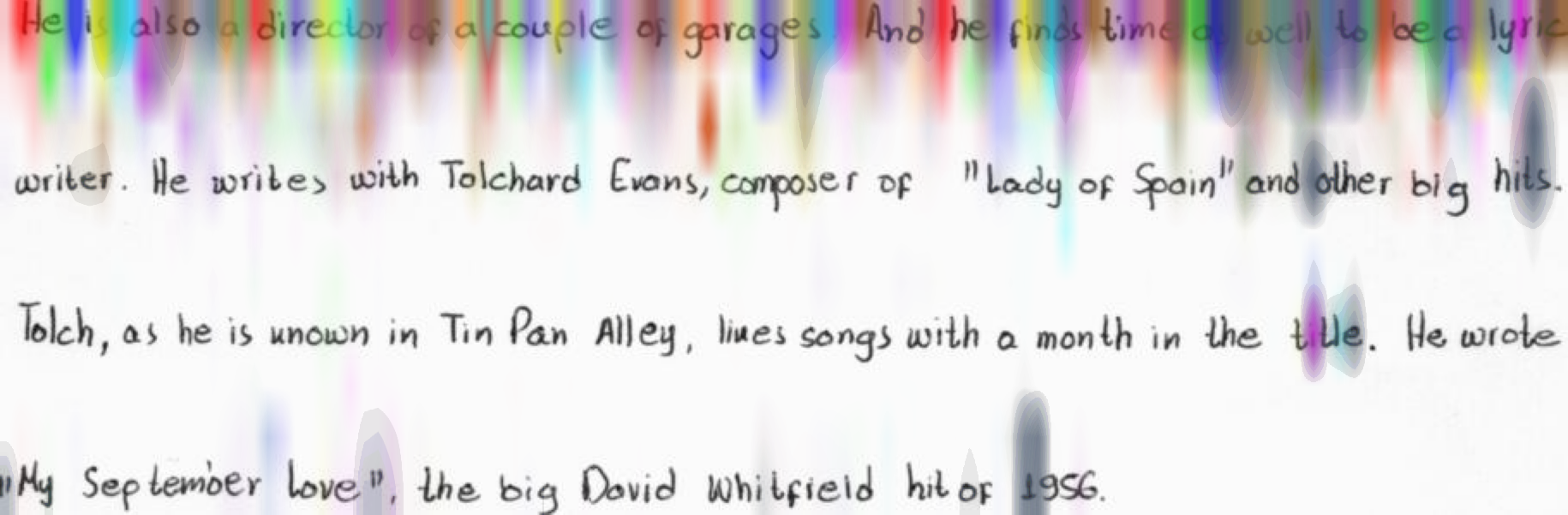}
    \end{subfigure}
    \\[0.3cm]
    \begin{subfigure}[c]{0.45\textwidth}
        \centering
        \includegraphics[width=\textwidth, frame]{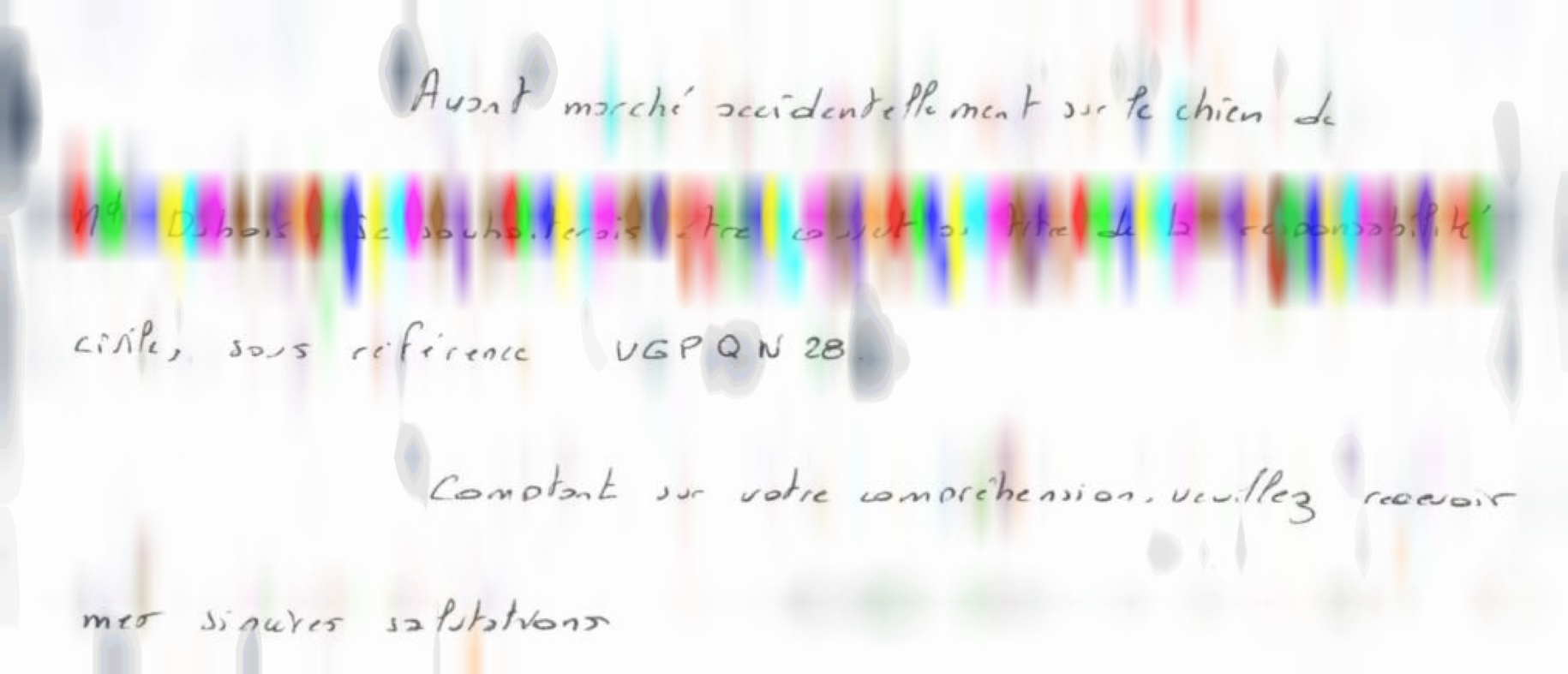}
    \end{subfigure}  
    \hfill
    \begin{subfigure}[c]{0.45\textwidth}
        \centering
        \includegraphics[width=\textwidth, frame]{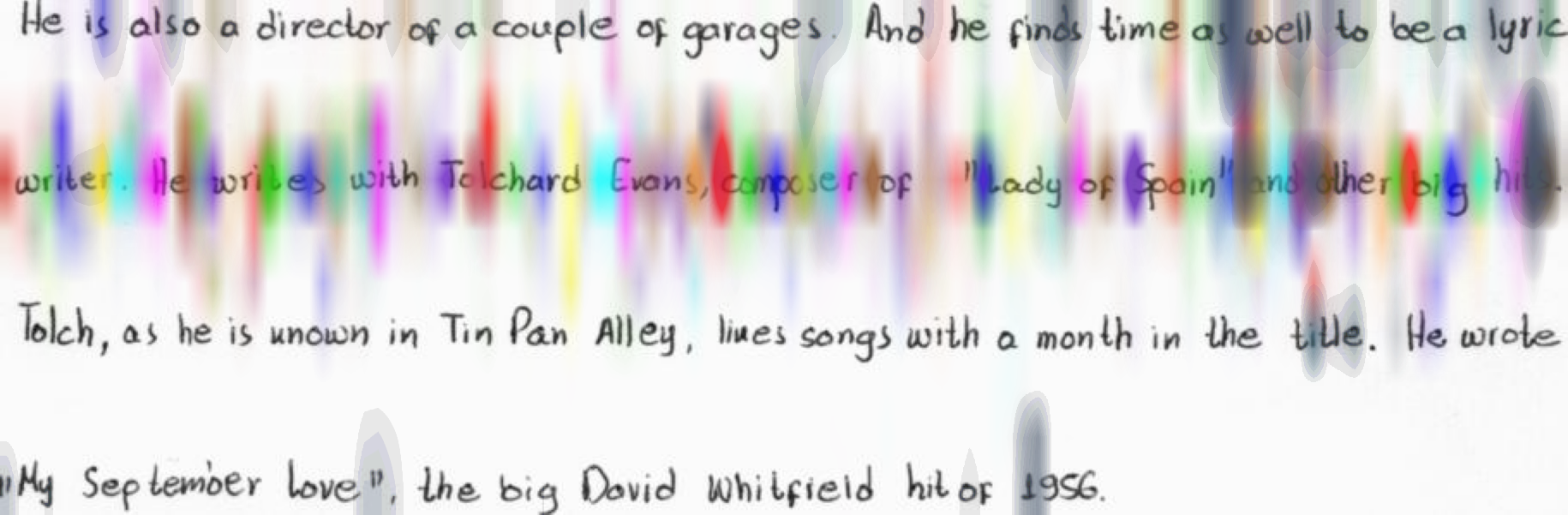}
    \end{subfigure}   
    \\[0.3cm]
    \begin{subfigure}[c]{0.45\textwidth}
        \centering
        \includegraphics[width=\textwidth, frame]{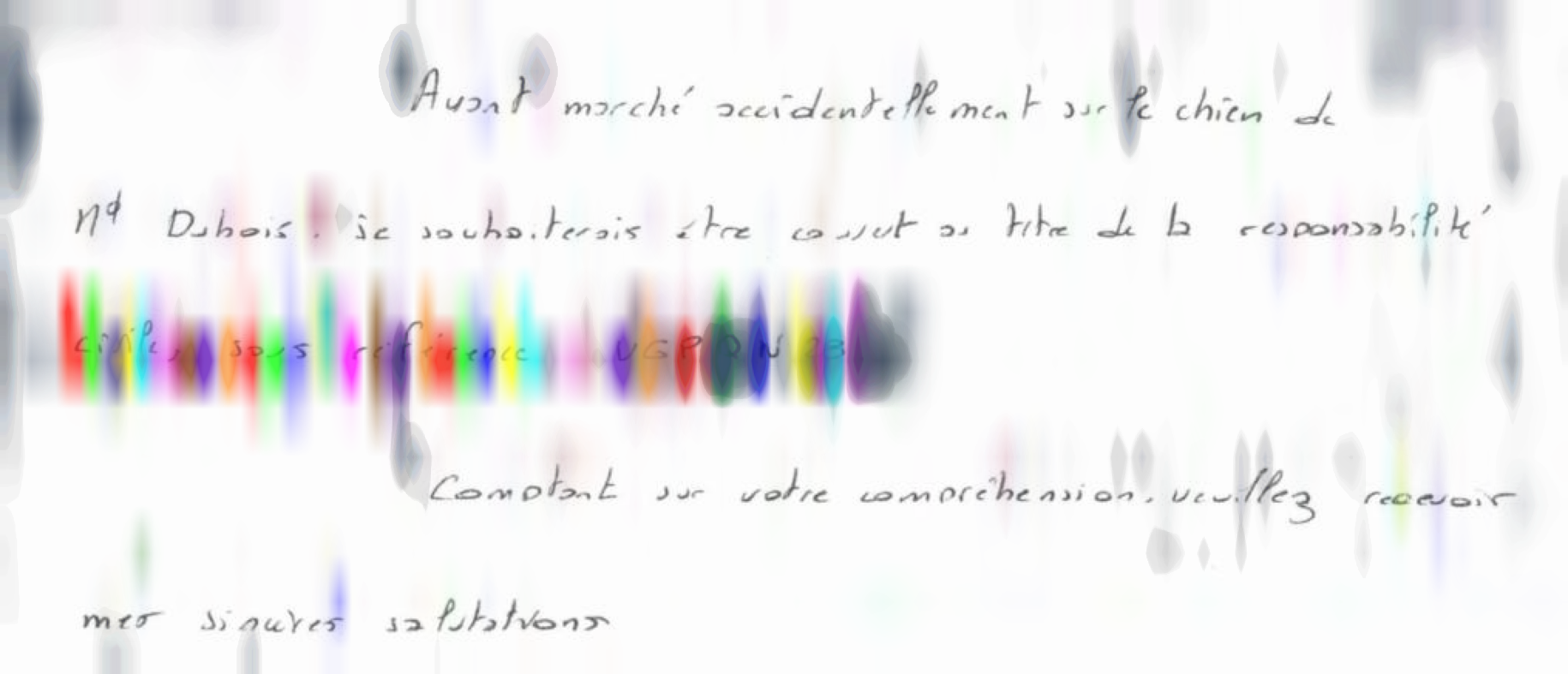}
    \end{subfigure}    
    \hfill
    \begin{subfigure}[c]{0.45\textwidth}
        \centering
        \includegraphics[width=\textwidth, frame]{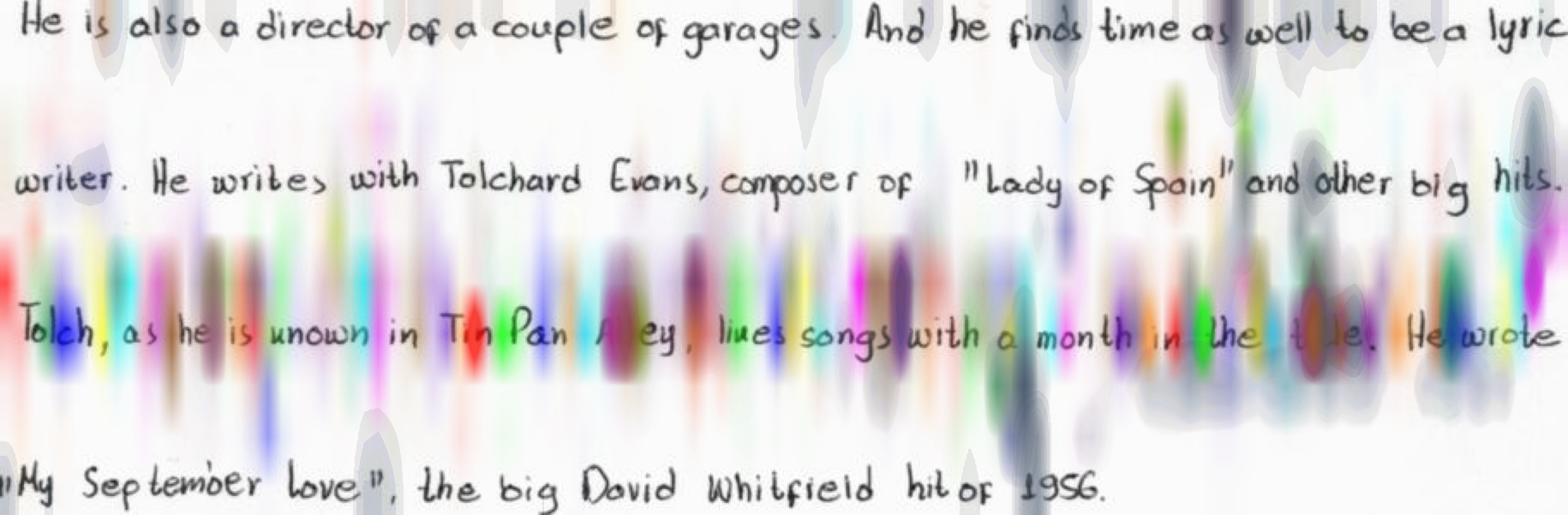}
    \end{subfigure}
    \\[0.3cm]
    \begin{subfigure}[c]{0.45\textwidth}
        \centering
        \includegraphics[width=\textwidth, frame]{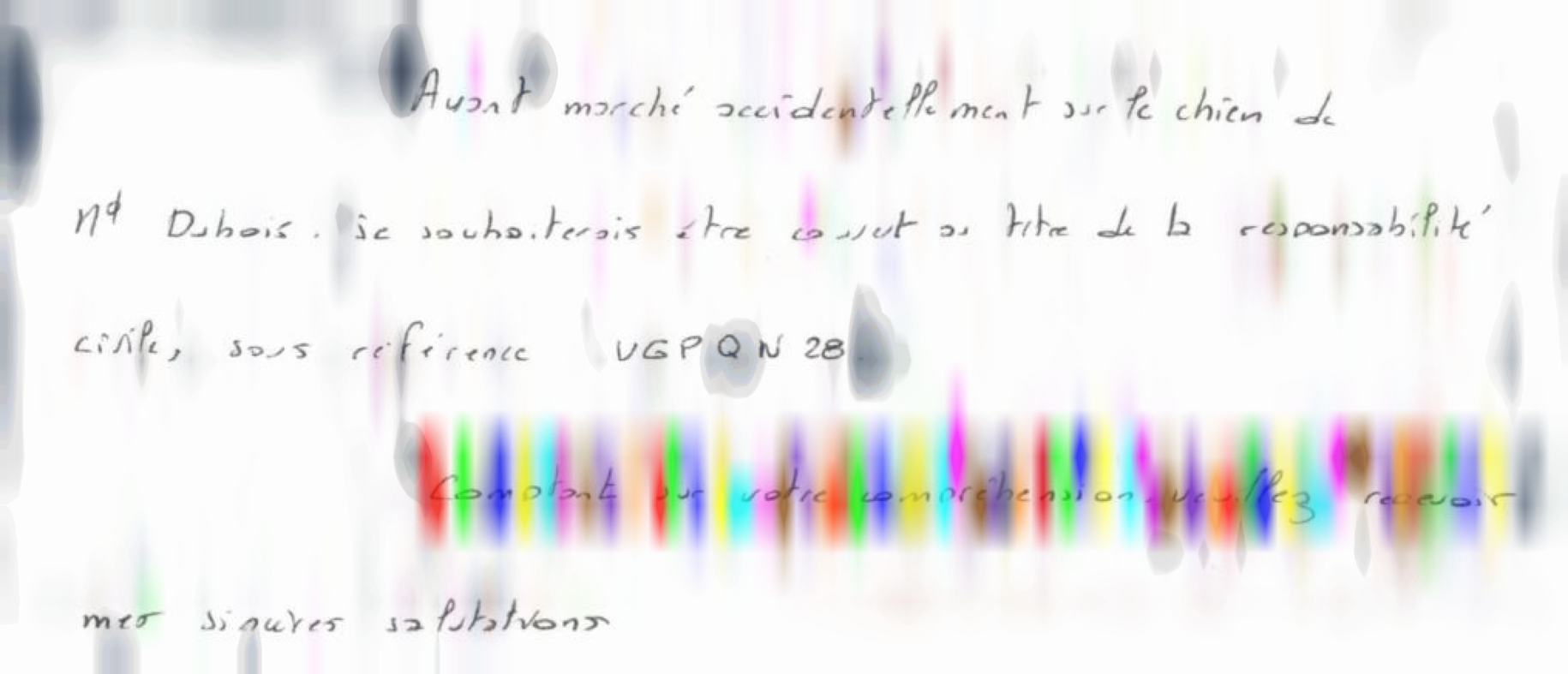}
    \end{subfigure}  
    \hfill  
    \begin{subfigure}[c]{0.45\textwidth}
        \centering
        \includegraphics[width=\textwidth, frame]{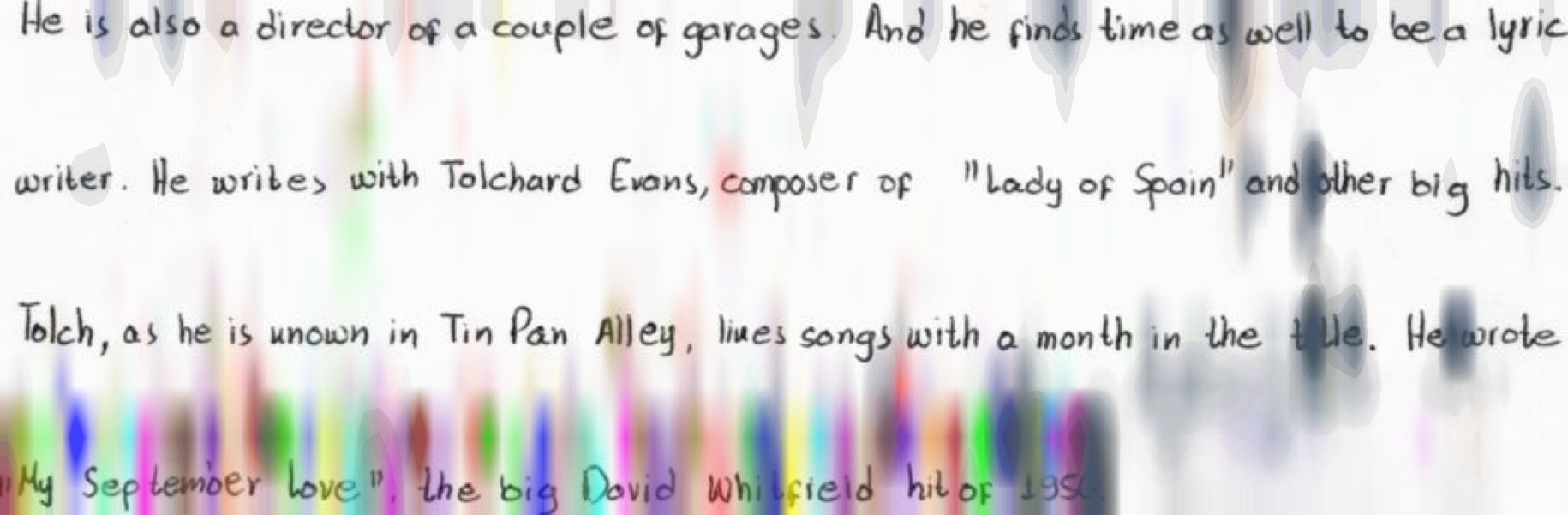}
    \end{subfigure}
    \\[0.3cm]
    \begin{subfigure}[c]{0.45\textwidth}
        \centering
        \includegraphics[width=\textwidth, frame]{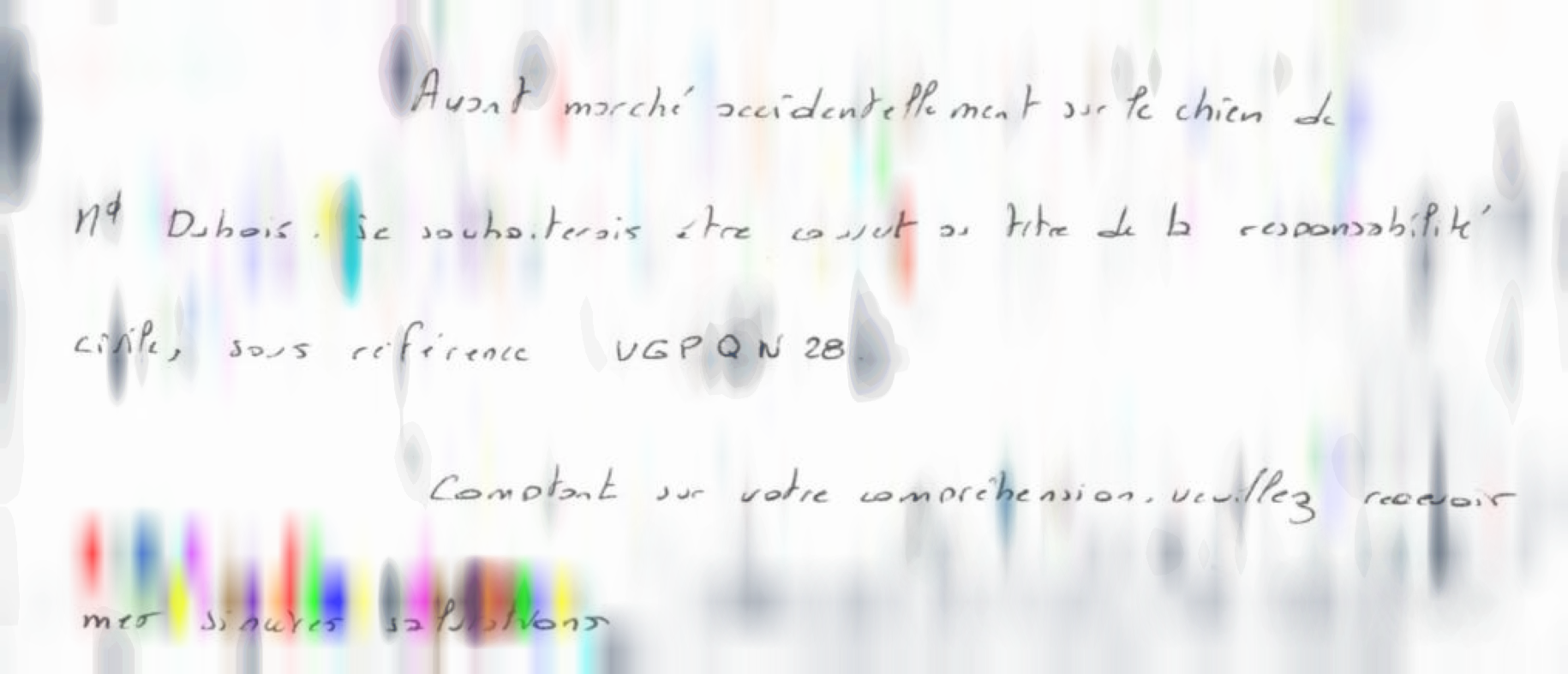}
    \end{subfigure}    
    \hfill
    \begin{subfigure}[c]{0.45\textwidth}
        \centering
        \includegraphics[width=\textwidth, frame]{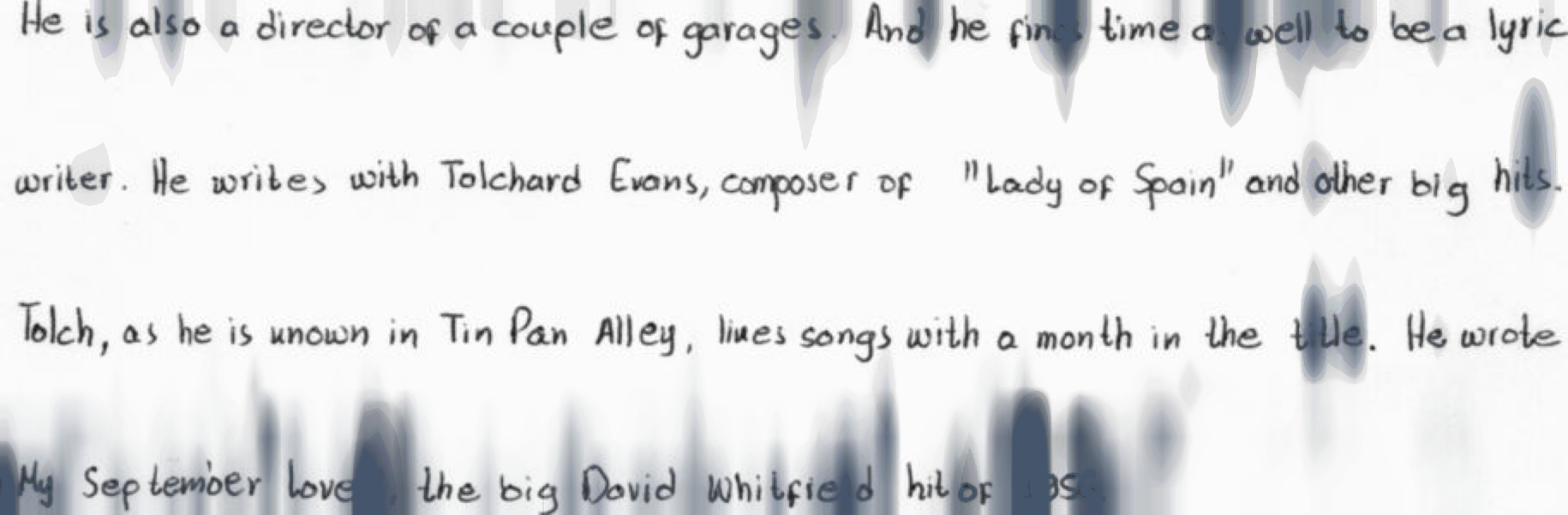}
    \end{subfigure}
    \\[0.3cm]
    \begin{subfigure}[c]{0.45\textwidth}
        \centering
        \includegraphics[width=\textwidth, frame]{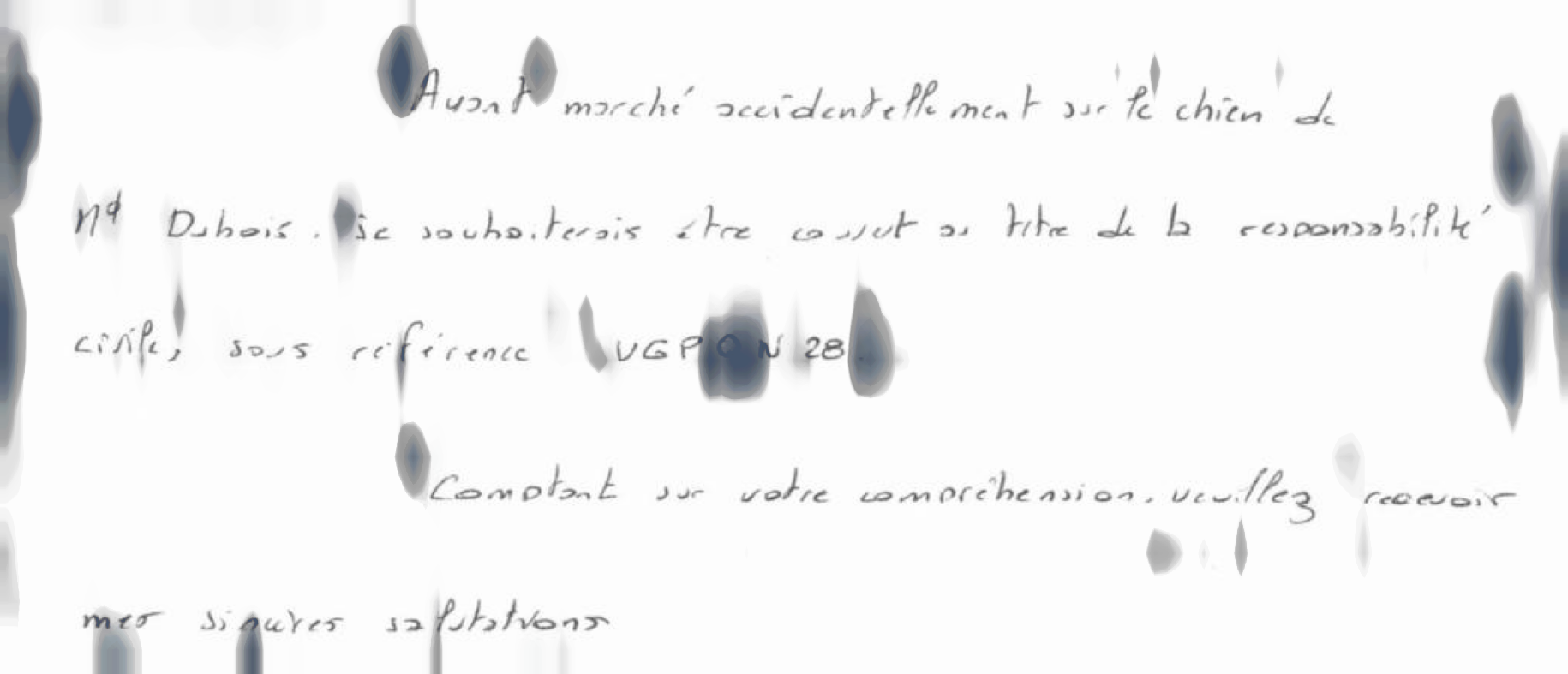}
    \end{subfigure}
    \hfill
    \begin{subfigure}[c]{0.45\textwidth}
        \centering
    \end{subfigure}

    \caption{Visualization of the attention weights for each line for a test image of RIMES-2011 (left) and IAM (right). Line attention maps are shown from top to bottom. Queries are represented with distinct colors drawn cyclically from a fixed palette, with gray for blank predictions.}
    \label{S-fig:visualization}
\end{figure*}

Although the decoding process of \modelns{} is performed in a single pass, we can group back the queries per text line to have a deeper look at the attention maps. 
Line-level attention maps are shown in Figure \ref{S-fig:visualization}, from top to bottom, for a test image of RIMES-2011 and IAM. The attention weights are from the cross-attention of the last transformer decoder layer. As one can see from the left images,  \modelns{} successfully localizes the text lines regardless of leading whitespace. Interestingly, for a given input image, the queries associated with blank predictions seem to focus on the same positions, regardless of the line. Moreover, there does not seem to be an intuitive explanation for the selected positions. One can note that the last image of each column exhibits only gray spots; this indicates that only blanks have been predicted for the whole line, so the following line queries are ignored.

\fi

\end{document}